\documentclass[10pt]{article}
\PassOptionsToPackage{table}{xcolor}
\usepackage[preprint]{tmlr}
\usepackage[utf8]{inputenc}
\usepackage{microtype}
\usepackage{inconsolata}
\usepackage{graphicx}
\usepackage{wrapfig}
\usepackage{placeins}
\usepackage{booktabs}
\usepackage{multirow}
\usepackage{amsmath}
\usepackage{amssymb}
\usepackage{hyperref}
\usepackage{url}

\newcommand{\ras}{RaS}
\definecolor{GainGreen}{RGB}{0,120,65}
\definecolor{LossRed}{RGB}{190,45,45}
\definecolor{DeltaGray}{RGB}{105,105,105}
\newcommand{\gain}[1]{\textsuperscript{\textcolor{GainGreen}{+\,#1}}}
\newcommand{\loss}[1]{\textsuperscript{\textcolor{LossRed}{$-$\,#1}}}
\newcommand{\same}{\textsuperscript{\textcolor{DeltaGray}{0.0}}}
\newcommand{\flopred}[1]{\textsuperscript{\textcolor{DeltaGray}{$-$#1\%}}}

\newcommand{\pK}{Pass@$k$}

\definecolor{TableGray}{RGB}{234, 234, 234}

\title{Rubrics as Selectors: Quality-Aware Trajectory Downsampling for Reinforcement Learning with Verifiable Rewards}
\author{\name Jiaye Feng$^{1}$, Jie Huang$^{1}$, Yuankun Liu$^{1}$, Tong Mo$^{1*}$, Weiping Li$^{1}$\\
\addr $^{1}$School of Software and Microelectronics, Peking University, Beijing, China\\
$^{*}$Corresponding author.}

\def\month{MM}  % Insert the two-digit month for the camera-ready version.
\def\year{YYYY} % Insert the four-digit year for the camera-ready version.
\def\openreview{\url{https://openreview.net/forum?id=XXXX}} % Update for camera-ready.

\begin{document}
\maketitle

\begin{abstract}
Reinforcement Learning with Verifiable Rewards (RLVR) trains policies from automatically checked outcomes, yet answer correctness does not guarantee a sound solution process. Rigorous trajectories and those containing invalid intermediate steps, missing justification, or unnecessary detours can receive the same positive reward despite differing in training utility. This mismatch motivates selecting better trajectories for policy updates while preserving binary verification. We introduce \textbf{Rubrics as Selectors (\ras{})}, an online trajectory downsampling framework that uses a strong external LLM judge and an explicit, domain-adaptable rubric to rank verifier-correct rollouts by process quality. \ras{} retains higher-scoring correct trajectories and matched incorrect trajectories to form a half-size update set. Rubric scores guide selection only, while binary verifier rewards remain unchanged. Across two base models and mathematical-reasoning and code-generation tasks, \ras{} generally outperforms full-update RLVR, maximum-variance downsampling, and random or low-rubric selection in domain while remaining competitive out of domain. By retaining all rollouts but using quality-aware downsampling to halve trajectories for actor optimization, \ras{} improves both performance and end-to-end training efficiency across models and tasks.
\end{abstract}

\section{Introduction}
\label{sec:intro}

\begin{wrapfigure}{r}{0.49\textwidth}
    \centering
    \vspace{-0.5\baselineskip}
    \includegraphics[width=0.85\linewidth]{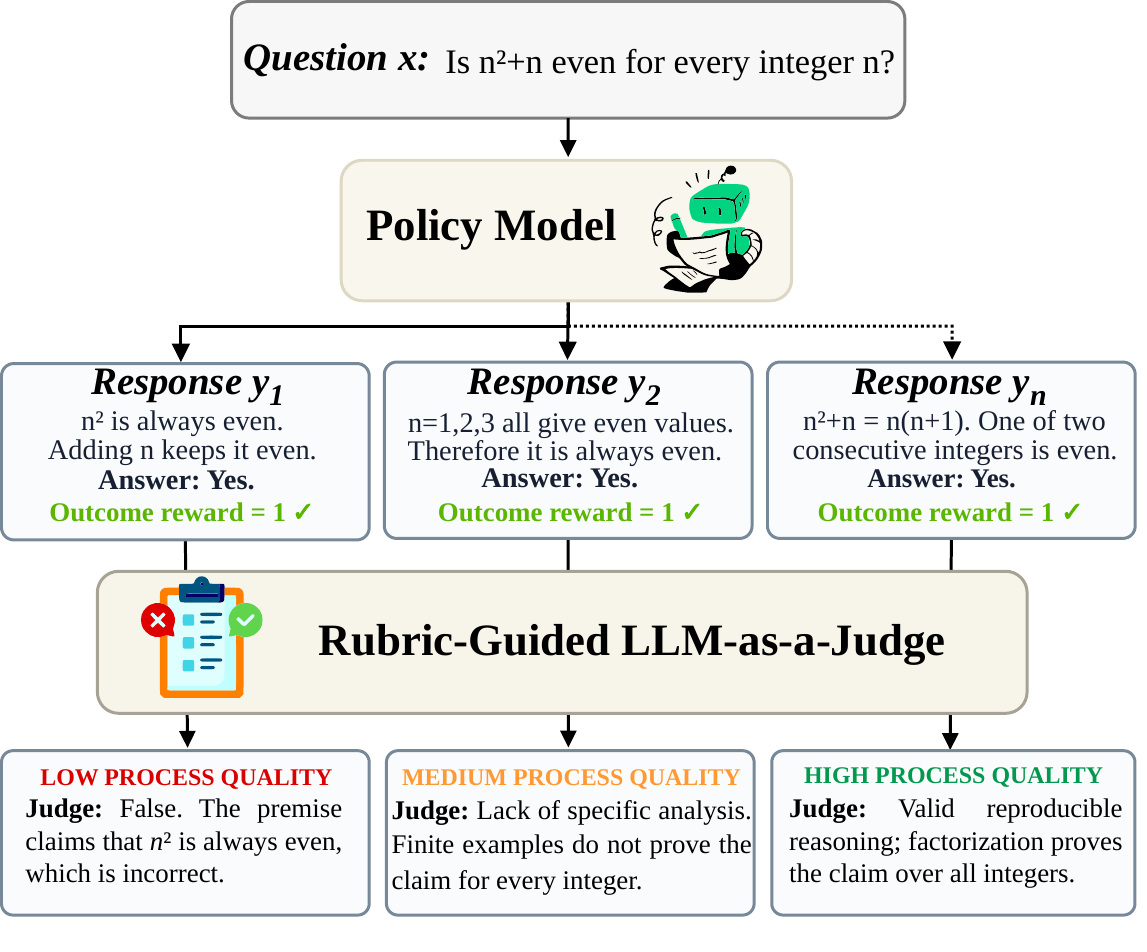}
    \caption{Same reward, different process quality among verifier-correct responses.}
    \label{fig:motivation}
    \vspace{-0.8\baselineskip}
\end{wrapfigure}

Reinforcement Learning with Verifiable Rewards (RLVR) improves language model reasoning by turning automatically checkable outcomes into scalable supervision~\citep{guo2025deepseek, team2026kimi, yang2025qwen3,qiao2026mimo}. Yet this outcome-level signal is coarse: a verifier can establish that a final answer is correct without establishing that the underlying trajectory is valid, complete, or well justified~\citep{lightman2024let,arcuschin2025chain}. Under binary verification, rigorous solutions and trajectories containing invalid intermediate steps, missing justification, or unnecessary detours may all receive the same positive reward and enter policy updates~\citep{guo2025right,yuan2026curing,ye2025beyond,yu2026outcome,tan2026understanding}. These process-invalid but verifier-positive trajectories act as false-positive supervision, potentially teaching the policy to reproduce incorrect reasoning patterns.

Figure~\ref{fig:motivation} illustrates how responses to the same problem receive the same positive reward despite substantial differences in reasoning quality. A rubric-guided judge makes these differences explicit through predefined criteria, providing an interpretable basis for selecting update data. We therefore ask: can prioritizing verifier-correct trajectories with higher process quality improve policy learning?

Prior work uses process reward model (PRM) scores~\citep{ye2025beyond} or heuristic signals~\citep{xu2025not,xu2026prune} to filter rollouts while retaining verifiable rewards for optimization. However, these approaches often do not expose explicit, domain-adaptable criteria for what constitutes a high-quality trajectory, limiting their interpretability and transferability across tasks. Existing studies also provide limited controlled evidence on how selecting verifier-correct trajectories of different process quality affects both Avg@$k$ and \pK{} under the same update budget. We address these gaps with rubrics tailored to each domain and matched comparisons among high-quality, low-quality, and randomly selected trajectories.

Accordingly, we introduce \textbf{Rubrics as Selectors} (\ras{}), an online framework that turns explicit, task-defined process criteria into a transparent trajectory-selection rule. An LLM judge applies the rubric to verifier-correct trajectories, producing interpretable dimension-level assessments explaining why trajectories are preferred. \ras{} retains the higher-ranked correct trajectories and a matched subset of incorrect trajectories to form a half-size update set, approximately preserving the reward composition under the same update budget. Because the judge changes only which trajectories enter optimization, the original verifier remains the sole training reward and the full on-policy rollout pool is preserved for exploration.

To test whether process quality drives training utility, we compare \ras{} with Full update at the same rollout budget and with MaxVar, Random-half, and Lowest-rubric at both the same rollout budget and the same number of updated trajectories. Experiments on Qwen3-4B-Base~\citep{yang2025qwen3} and MiMo-7B-Base~\citep{xiaomi2025mimo} span mathematics and code generation, with separately designed rubrics for each domain, and evaluate both Avg@$k$ and \pK{}. High-rubric selection yields the strongest in-domain results overall, improving over full-update RLVR and MaxVar while remaining competitive on out-of-domain benchmarks. By processing only half of the trajectories during actor optimization, it also reduces actor computation and improves end-to-end training efficiency. Repeated scoring and cross-judge agreement analyses further support the reliability and stability of the judge-based rankings and selections.

Our contributions are summarized below.
\begin{itemize}
    \item We propose \ras{}, an interpretable online trajectory downsampling framework designed for RLVR, using domain-specific rubrics with explicit, customizable criteria for process quality. It prioritizes verifier-correct trajectories with higher process quality for policy updates while preserving binary verifier rewards and the full rollout pool for exploration.
    
    \item We analyze how rubric selection enriches process quality while approximately preserving group-relative advantage estimates. Controlled comparisons among highest-scoring, lowest-scoring, and randomly sampled verifier-correct trajectories examine effects on policy learning.
    
    \item Experiments across two models, two rollout budgets, and mathematics and code tasks demonstrate improved in-domain performance over full-update RLVR and competitive out-of-domain results with approximately half the actor-update FLOPs. Repeated scoring and independent GPT-6.1~Sol audits support the stability and reasonableness of the selection signal.
\end{itemize}

\section{Related Work}
\label{sec:related}

\paragraph{Reinforcement Learning with Verifiable Rewards.}
RLVR typically alternates on-policy generation, outcome verification, and policy updates, enabling scalable reasoning post-training~\citep{yang2025qwen3,team2026kimi,qiao2026mimo}. Group-relative methods compare responses to the same prompt to estimate advantages without a separate value model~\citep{guo2025deepseek,liu2025understanding,yu2026dapo}. Each update changes the distribution of subsequent rollouts, so reinforcing flawed reasoning can make similar errors recur. This matters because correct outcomes can conceal invalid intermediate steps that outcome supervision does not distinguish~\citep{guo2025right,yuan2026curing,yu2026outcome,tan2026understanding}. Controlling which trajectories enter updates therefore complements reliable outcome verification.

\paragraph{Process Supervision.}
Process supervision supplies feedback on intermediate reasoning beyond final-answer correctness, including search-derived step assessments~\citep{li2025enhancing}. PRMs provide learned step-level reward signals~\citep{lightman2024let,luo2024improve}, and PRPO combines process-derived advantages with outcome advantages during policy optimization~\citep{ding2026prpo}. Rubric-based methods translate explicit criteria into response-level or step-wise rewards~\citep{gunjal2026rubrics,yuan2026curing,xie2026step}, or derive training signals from criterion-wise rankings~\citep{li2026rlvr}. Such feedback can expose unsupported steps and highlight specific reasoning weaknesses, but directly optimizing it changes the reward objective and introduces sensitivity to assessment errors or reward exploitation~\citep{ye2025beyond,tan2026papo}. \ras{} uses rubric scores to select verifier-correct trajectories while retaining binary rewards for optimization, separating process-quality selection from reward design.

\paragraph{RL Data Selection.}
RL data selection comprises prompt selection and rollout selection within each prompt. Prompt-level approaches allocate training effort using outcome variation, response length, learning dynamics, or estimated data influence~\citep{zheng2026act,chen2025lspo,cui2026learning,tan2026understanding,bae2025online}. Such prompt-level allocation does not directly distinguish process quality among responses to the same question. Rollout-level methods instead select individual responses, including variance-based downsampling~\citep{xu2025not}, filtering by process--outcome agreement~\citep{ye2025beyond}, and pruning during generation~\citep{xu2026prune}. Building on task-specific rubric criteria~\citep{zhou2025breaking}, \ras{} ranks verifier-correct trajectories by process quality using customizable dimensions. Highest-score, lowest-score, and random selection comparisons test how selection direction affects policy learning.

\section{Method}
\label{sec:method}

\begin{figure*}[t]
    \centering
    \includegraphics[width=1.0\textwidth]{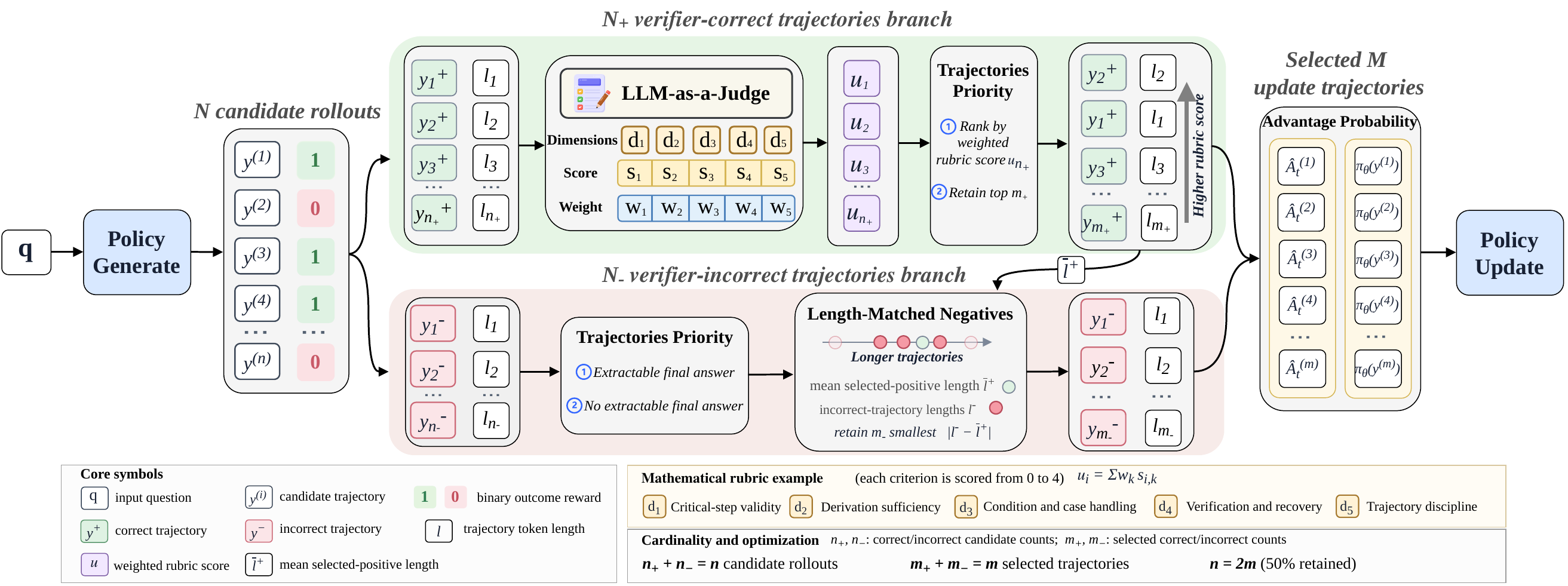}
    \caption{Overview of \ras{}. A binary verifier separates correct and incorrect trajectories within on-policy rollout groups. A domain-adaptable rubric ranks only the verifier-correct subset, after which balanced selection forms a half-size update set without reducing rollout-time exploration. Advantages are recomputed on this set, while policy optimization retains binary rewards. The mathematical rubric uses scores $u_i=u(y_i)$.}
    \label{fig:method-overview}
\end{figure*}

Figure~\ref{fig:method-overview} summarizes the pipeline. Within each prompt's on-policy rollout group, \ras{} first ranks process quality among verifier-correct trajectories, then constructs a distribution-preserving update subset, and finally applies the unchanged RL objective to that subset.

\subsection{Rubric-Guided Process Quality}

For each prompt $x$, the current policy independently samples a rollout group $\mathcal R_x=\{y_1,\ldots,y_R\}$. A verifier assigns the binary outcome reward $r(x,y)\in\{0,1\}$, separating trajectories that reach a verified answer from those that do not. Among verifier-correct responses to the same prompt, we compare how well the reasoning supports the final answer using the rubric defined below.

In mathematical reasoning, prior studies identify invalid intermediate steps and unsupported derivations even when final answers are correct~\citep{lightman2024let,guo2025right,yuan2026curing}. For code, documented reasoning flaws motivate checks on completeness and reasoning--implementation consistency~\citep{xue2026empirical}, while self-debugging research motivates effective verification and recovery~\citep{chen2024teaching}. We represent process quality with a domain-adaptable $d$-dimensional rubric, instantiated for mathematics and code in Figures~\ref{fig:math-rubric} and~\ref{fig:code-rubric}, respectively. Mathematics emphasizes critical-step validity, derivation sufficiency, and condition handling, while code emphasizes algorithmic validity, reasoning--implementation consistency, and specification compliance. Both domains also assess verification, recovery, and trajectory discipline. The external judge assigns an anchored score $s_j(y)\in\{0,1,2,3,4\}$ to each dimension, which is aggregated as
\begin{equation}
\small
\label{eq:utility}
    u(y)=\sum_{j=1}^{d}w_js_j(y),
    \qquad
    \sum_{j=1}^{d}w_j=1.
\end{equation}

Balancing judging performance, API cost, and response speed, we use \texttt{DeepSeek-V4.1-Flash-1017}~\citep{xu2026deepseek} as the external rubric judge to assess trajectory quality during online training. Complete criteria, weights, and judge prompts are provided in Appendix~\ref{app:judge-prompts}.

The purpose of this ranking is to enrich the update subset with higher-quality correct trajectories. For analysis, consider a binary notion of process quality within a mixed-reward rollout group, and let $\eta_x\in(0,1)$ be the high-quality fraction among verifier-correct responses. If high- and low-quality correct trajectories are retained with probabilities $\alpha_x$ and $\beta_x$, respectively, the high-quality fraction after selection is
\begin{equation}
\label{eq:quality-enrichment}
\eta_x^{\mathrm{sel}}
=\frac{\eta_x\alpha_x}{\eta_x\alpha_x+(1-\eta_x)\beta_x},
\qquad
\eta_x^{\mathrm{sel}}>\eta_x
\;\Longleftrightarrow\;
\alpha_x>\beta_x.
\end{equation}
An informative rubric enriches process quality, while random selection preserves the original fraction in expectation and reversed ranking lowers it. Retaining exactly half of correct trajectories gives $\eta_x\alpha_x+(1-\eta_x)\beta_x=1/2$. This dependence on ranking reliability motivates matched High, Random, and Low comparisons to evaluate downstream training benefits.

\subsection{Distribution-Preserving Trajectory Selection}

Using this ranking, let $\mathcal C_x$ and $\mathcal N_x$ denote the verifier-correct and verifier-incorrect trajectories, and set the actor-update budget to $M=R/2$. We aim to preserve the original positive-to-negative ratio so that downsampling improves trajectory quality without substantially shifting the balance of positive and negative learning signals. Retaining approximately half of each class preserves this ratio and keeps recomputed group-relative advantages close to those of the original rollout group while reducing actor computation. Let $n_x=|\mathcal C_x|$, order correct trajectories by decreasing rubric score, and define $k_x=\lfloor n_x/2\rfloor$. The number of selected correct and incorrect trajectories is
\begin{equation}
\small
\label{eq:budget}
m_x^+=
\begin{cases}
n_x/2, & n_x\ \text{even},\\
    \min\!\left\{k_x+\mathbb I[u(y_{(k_x+1)})\geq\bar u_x],M-1\right\}, & n_x\geq3\ \text{odd},\\
1, & n_x=1,
\end{cases}
\qquad m_x^-=M-m_x^+.
\end{equation}
Here, $\bar u_x$ is the mean rubric score among correct trajectories. Even counts are halved exactly. For odd counts, $k_x$ and $k_x+1$ are equally close to the ideal half-count. We dynamically retain the boundary trajectory when its score is at least $\bar u_x$, rounding upward at or above the mean and downward otherwise. The cap at $M-1$ and the $n_x=1$ case retain both reward classes when present. All-correct and all-incorrect groups are uniformly downsampled because their group-relative advantages are zero.

We retain the $m_x^+$ highest-scoring correct trajectories. Incorrect candidates with an extractable answer or complete program receive priority, with length matching to the selected-correct mean within each tier (Appendix~\ref{app:selection-details}). Together, the subsets form $\mathcal S_x$ with $|\mathcal S_x|=M$. All rollouts support exploration and verification, while only the selected half enters actor optimization.

\subsection{Preserving the Group-Relative Learning Signal}

The selection rule above relies on the larger rollout group to estimate the current policy's prompt-level success probability. Let $q_x=\Pr(r=1\mid x)$, $\widehat q_{\mathcal R,x}=n_x/R$, and $\widehat q_{\mathcal S,x}=m_x^+/M$. Let $\widehat P_{\mathcal R,x}$ and $\widehat P_{\mathcal S,x}$ denote the empirical binary-reward distributions before and after selection. Under independent sampling, proportional downsampling has two useful properties:
\begin{equation}
\small
\label{eq:distribution-preservation}
\operatorname{Var}(\widehat q_{\mathcal R,x})
=\frac{q_x(1-q_x)}{R},
\qquad
D_{\mathrm{TV}}(\widehat P_{\mathcal R,x},\widehat P_{\mathcal S,x})
=
\begin{cases}
0, & n_x\ \text{even},\\
1/R, & n_x\ \text{odd}.
\end{cases}
\end{equation}
The variance term explains why a larger rollout budget better represents the correct/incorrect distribution. The total-variation term shows that halving each class preserves the empirical distribution exactly for even counts and incurs unavoidable rounding for odd counts. Both quantities decrease with $R$.

Given this preserved class proportion, we recompute advantages on the selected group using the unchanged binary rewards. If $p_x=\widehat q_{\mathcal S,x}$, population-standard-deviation normalization yields
\begin{equation}
\small
\label{eq:binary-advantages}
\widehat A_i
=\frac{r_i-\bar r_{\mathcal S_x}}{\sigma_{\mathcal S_x}+\varepsilon},
\qquad
\widehat A^+=\sqrt{\frac{1-p_x}{p_x}},
\qquad
\widehat A^-=-\sqrt{\frac{p_x}{1-p_x}}.
\end{equation}
The two closed-form expressions neglect the numerical stabilizer $\varepsilon$ and apply to groups containing both reward classes. Advantage magnitudes are preserved when class proportions are unchanged; odd-count rounding perturbs them, especially near class imbalance. Thus, \ras{} changes positive-trajectory composition while approximately preserving the group-relative advantage scale.

Length matching aims to mitigate additional token-weighting bias caused by response-length differences after downsampling under the token-mean objective. Let $T_x^\pm$ denote selected token counts and $\bar\ell_x^\pm$ the corresponding mean per-token objectives. The prompt contribution is
\begin{equation}
\small
\label{eq:token-balance}
\mathcal J_x=\frac{T_x^+}{T_x^++T_x^-}\bar\ell_x^+
+\frac{T_x^-}{T_x^++T_x^-}\bar\ell_x^-,
\qquad
\frac{T_x^+}{T_x^-}\approx\frac{m_x^+}{m_x^-}.
\end{equation}
Matching negative trajectories to the selected-positive mean length keeps token proportions close to sample proportions, reducing length-induced imbalance in the selected update set.

\subsection{RL Objective and Gradient Interpretation}

The preceding analysis clarifies the intervention: proportional selection approximately preserves the binary reward distribution and group-relative advantage scale, while rubric ranking changes which trajectories instantiate the positive class. We therefore retain the standard DAPO token-mean policy objective~\citep{yu2026dapo} and never add rubric scores to the reward or loss:
\begin{equation}
\small
\label{eq:rgts-token-loss}
\ell_{i,t}^{\mathrm{RaS}}(\theta)
=\min\!\left\{
\rho_{i,t}\widehat A_i,
\operatorname{clip}\!\left(\rho_{i,t},\,1-\epsilon_{\mathrm{low}},\,1+\epsilon_{\mathrm{high}}\right)\widehat A_i
\right\}.
\end{equation}
We then aggregate the selected trajectories with the token-mean objective
\begin{equation}
\small
\label{eq:rgts-objective}
\mathcal J_{\mathrm{RaS}}(\theta)
=\mathbb E\!\left[
\frac{1}{T_x}\sum_{i=1}^{M}\sum_{t=1}^{|y_i|}
\ell_{i,t}^{\mathrm{RaS}}(\theta)
\right].
\end{equation}
Here $\rho_{i,t}=\pi_\theta(y_{i,t}\mid x,y_{i,<t})/\pi_{\theta_{\mathrm{old}}}(y_{i,t}\mid x,y_{i,<t})$ and $T_x=\sum_{i=1}^{M}|y_i|$, with $y_i$ indexing only the selected trajectories in $\mathcal S_x$. The expectation is over prompts and on-policy rollout groups; clipping bounds and all optimizer settings are shared with the baselines.

Because the objective is unchanged, \ras{} affects policy updates through data composition. Full update uses all candidate trajectories, whereas \ras{} prioritizes higher-scoring correct trajectories and retains a length-matched subset of incorrect trajectories. Only selected trajectories contribute to the update gradient, shifting its composition toward higher-quality reasoning. The matched High, Random, and Low experiments evaluate how the quality of selected correct trajectories affects policy learning.

\section{Experiments}
\label{sec:experiments}

\subsection{Research Questions}

We organize the experiments around four questions. \textbf{RQ1} asks whether the external judge provides credible and stable rubric assessments, as measured by an independent GPT-6.1~Sol audit and repeated scoring of fixed trajectories. \textbf{RQ2} examines whether trajectory selection improves downstream performance over Full update and alternative selection methods, including comparisons under matched update budgets and ablations over selection direction. \textbf{RQ3} examines training dynamics through selected trajectory lengths, rubric-score distributions of selected and discarded responses, and prompt-level score trends over training. \textbf{RQ4} quantifies practical efficiency through training time, actor computation, judge overhead, and API cost.

\subsection{Experimental Setup}

We train Qwen3-4B-Base~\citep{yang2025qwen3} and MiMo-7B-Base~\citep{xiaomi2025mimo} with \texttt{verl}~\citep{sheng2025hybridflow}, group-relative optimization, and the DAPO token-mean objective. Base checkpoints let us examine trajectory-quality differences directly from pretrained distributions, without additional shaping by SFT. Mathematical training uses subsets of DAPO-Math-17k, while code training uses subsets of TACO-Cobalt~\citep{li2023taco,chen2026cobalt}. Downsampling methods use $8\!\rightarrow\!4$ and $16\!\rightarrow\!8$ rollout-to-update budgets, whereas Full update uses $8\!\rightarrow\!8$ and $16\!\rightarrow\!16$, respectively.

We evaluate mathematical checkpoints on MATH-500~\citep{hendrycks2021measuring}, Minerva Math~\citep{lewkowycz2022solving}, GPQA-Diamond~\citep{rein2023gpqa}, and MuSR~\citep{sprague2024musr}, and code checkpoints on HumanEval+~\citep{chen2021evaluating,liu2023evalplus} and MBPP+~\citep{evalperf}. Avg@$k$ measures average response accuracy, while Pass@$k$ measures success coverage across $k$ attempts, which can benefit from solution diversity. We use $k=32$ for MATH-500 and Minerva Math, and $k=8$ for GPQA-Diamond and MuSR, and $k=16$ for HumanEval+ and MBPP+. Both metrics are averaged over problems, with calculation details in Appendix~\ref{app:metrics}.

Base denotes zero-shot evaluation, and Full update optimizes all generated trajectories. MaxVar~\citep{xu2025not} selects half to maximize binary-reward variance. \ras{} (High), Random-half, and Lowest-rubric (Low) select correct trajectories by highest score, uniform sampling, and lowest score, respectively. They share the same half-size budget, class-count rule, and length-matched negative selection (Appendix~\ref{app:selection-details}). Other training parameters and settings are identical within each model and domain (Appendix~\ref{app:training}). Dataset construction, verification, prompts, and evaluation details appear in Appendices~\ref{app:data}--\ref{app:metrics}.

\subsection{Judge Reliability Analysis}

\paragraph{Stratified sampling.} For both models, we apply the same sampling procedure to DAPO-Math-17k questions, generating 16 responses per question and defining four difficulty strata by the number of verifier-correct responses: $4$--$6$, $7$--$9$, $10$--$12$, and $13$--$15$. Fewer correct responses indicate greater difficulty for the evaluated policy. Within each stratum, we independently sample three batches of eight questions, using different questions across batches, to examine whether judge reliability and scoring consistency vary with difficulty.

\paragraph{Independent GPT-6.1~Sol audit.} GPT-6.1~Sol~\citep{openai2026gpt61sol} independently checks whether each DeepSeek score and rationale is supported by the trajectory and rubric, using the prompt in Figure~\ref{fig:judge-audit-prompt}. The audit pass rate ranges from 82.0\% to 87.4\% for Qwen and from 84.0\% to 93.2\% for MiMo across difficulty strata (Tables~\ref{tab:judge-repeat-qwen} and~\ref{tab:judge-repeat-mimo}). Agreement across difficulty strata suggests that most assessments are supported by the rubric and trajectory, providing evidence beyond the primary judge's own consistency. The audit is post hoc and does not affect training. Annotated examples appear in Appendix~\ref{app:cases}.

\paragraph{Repeated-scoring consistency.} Each sampled batch is scored three times with the same questions, trajectories, judge, and rubric. This yields Spearman correlations of 0.771--0.914 and top-half selection overlaps of 83.6\%--93.9\% across models and strata. Both metrics have variances at most $3.2\times10^{-3}$ across the three sampled batches, supporting stable and reproducible ranking and selection. The high overlap indicates that repeated judging preserves broadly similar update subsets despite residual scoring variation. Cross-judge comparisons appear in Appendix~\ref{app:judge-reliability}.

\begin{table*}[t]
\centering
\footnotesize
\begin{minipage}[t]{0.48\textwidth}
\centering
\setlength{\tabcolsep}{2.5pt}
\caption{Repeated-scoring consistency and GPT-6.1~Sol audit pass rate on fixed Qwen3-4B-Base trajectories. Means are percentages; variances are in units of $10^{-3}$.}
\label{tab:judge-repeat-qwen}
\begin{tabular}{lrrrrrr}
\toprule
& \multicolumn{2}{c}{Spearman} & \multicolumn{2}{c}{Overlap} & \multicolumn{2}{c}{Pass rate}\\
\cmidrule(lr){2-3}\cmidrule(lr){4-5}\cmidrule(lr){6-7}
Correct count & Mean & Var. & Mean & Var. & Mean & Var.\\
\midrule
$4$--$6$   & 82.5 & 0.9 & 84.3 & 0.3 & 87.4 & 0.5\\
$7$--$9$   & 77.1 & 0.6 & 85.3 & 1.2 & 82.0 & 0.1\\
$10$--$12$ & 85.6 & 3.2 & 89.3 & 0.5 & 84.2 & 0.5\\
$13$--$15$ & 91.4 & 0.8 & 93.9 & 0.6 & 85.4 & 0.2\\
\bottomrule
\end{tabular}
\end{minipage}
\hfill
\begin{minipage}[t]{0.48\textwidth}
\centering
\setlength{\tabcolsep}{2.5pt}
\caption{Repeated-scoring consistency and GPT-6.1~Sol audit pass rate on fixed MiMo-7B-Base trajectories. Means are percentages; variances are in units of $10^{-3}$.}
\label{tab:judge-repeat-mimo}
\begin{tabular}{lrrrrrr}
\toprule
& \multicolumn{2}{c}{Spearman} & \multicolumn{2}{c}{Overlap} & \multicolumn{2}{c}{Pass rate}\\
\cmidrule(lr){2-3}\cmidrule(lr){4-5}\cmidrule(lr){6-7}
Correct count & Mean & Var. & Mean & Var. & Mean & Var.\\
\midrule
$4$--$6$   & 80.5 & 2.7 & 83.6 & 0.8 & 93.2 & 1.0\\
$7$--$9$   & 88.5 & 1.2 & 91.0 & 0.4 & 87.4 & 0.5\\
$10$--$12$ & 86.8 & 0.2 & 86.3 & 1.4 & 90.1 & 1.1\\
$13$--$15$ & 88.6 & 1.0 & 92.3 & 0.4 & 84.0 & 1.8\\
\bottomrule
\end{tabular}
\end{minipage}
\end{table*}

\subsection{Main Results}

\paragraph{Consistent gains on mathematical benchmarks.}
Table~\ref{tab:main-results} shows that \ras{} improves both Avg@32 and Pass@32 over Full update and MaxVar on MATH-500 and Minerva Math in every model and rollout setting. Relative to Full, gains reach 2.9 percentage points in Avg@32 and 0.8 points in Pass@32. Averaged over the two in-domain benchmarks within each setting, the gains are 0.7--1.7 and 0.3--0.6 points, respectively. These gains require only half of the generated trajectories for updates.

\paragraph{Competitive out-of-domain transfer.}
On GPQA-Diamond and MuSR, \ras{} remains competitive with occasional small regressions relative to Full update. Avg@8 and Pass@8 each improve in five of eight comparisons, with the largest decreases limited to 0.3 and 0.6 points, respectively. Across the eight model--regime--benchmark comparisons, the unweighted mean changes are $+0.4$ points in Avg@8 and $+0.5$ points in Pass@8. MaxVar remains stronger on a few individual metrics, but \ras{} achieves higher two-benchmark mean Avg@8 and Pass@8 than MaxVar in every setting. Overall, gains are more consistent in domain, while out-of-domain performance remains competitive with Full update but varies across benchmarks and settings.

\begin{table*}[t]
\centering
\tiny
\setlength{\tabcolsep}{3.1pt}
\caption{Main results across base models and rollout-to-update regimes. Base checkpoints are shared across regimes and reported once. Green and red superscripts denote absolute increases and decreases relative to Full update; gray FLOP superscripts denote relative compute reductions. FLOPs count the actor\textquotesingle s forward and backward operations during updates. Bold marks the best results per model and regime, including ties. Values and scientific-notation coefficients are rounded to one~decimal~place.}
\label{tab:main-results}
\resizebox{\textwidth}{!}{
\begin{tabular}{llcc cc cc cc c}
\toprule
\multirow{2}{*}{Regime} & \multirow{2}{*}{Method}
& \multicolumn{2}{c}{MATH-500}
& \multicolumn{2}{c}{Minerva Math}
& \multicolumn{2}{c}{GPQA-Diamond}
& \multicolumn{2}{c}{MuSR}
& \multicolumn{1}{c}{Actor update}\\
\cmidrule(lr){3-4}\cmidrule(lr){5-6}\cmidrule(lr){7-8}
\cmidrule(lr){9-10}
& & Avg@32 & Pass@32 & Avg@32 & Pass@32
& Avg@8 & Pass@8 & Avg@8 & Pass@8 & FLOPs\\
\midrule
\rowcolor{TableGray}
\multicolumn{11}{c}{\textbf{Qwen3-4B-Base}}\\
Base & Zero-shot & 59.3 & 95.8 & 38.6 & 76.1 & 30.4 & 72.7 & 52.5 & 88.0 & --\\
\midrule
\multirow{3}{*}{$8\!\rightarrow\!4$}
& Full update & 77.2 & 96.6 & 47.2 & 80.1 & \textbf{34.2} & 79.8 & 53.1 & 87.6 & $7.1\!\times\!10^{17}$\\
& MaxVar      & 75.4\loss{1.8} & 96.6\same & 46.6\loss{0.6} & 80.5\gain{0.4} & \textbf{34.2}\same & 77.8\loss{2.0} & 53.1\same & \textbf{88.2}\gain{0.6} & $3.2\!\times\!10^{17}$\flopred{54.7}\\
& \ras{}     & \textbf{80.1}\gain{2.9} & \textbf{96.8}\gain{0.2} & \textbf{47.6}\gain{0.4} & \textbf{80.9}\gain{0.8} & 33.9\loss{0.3} & \textbf{80.3}\gain{0.5} & \textbf{53.6}\gain{0.5} & 88.0\gain{0.4} & $3.7\!\times\!10^{17}$\flopred{47.6}\\
\midrule
\multirow{3}{*}{$16\!\rightarrow\!8$}
& Full update & 81.1 & 96.4 & 48.8 & 78.3 & 34.1 & \textbf{77.8} & \textbf{53.9} & 88.5 & $1.7\!\times\!10^{18}$\\
& MaxVar      & 80.4\loss{0.7} & 96.2\loss{0.2} & 48.5\loss{0.3} & 77.6\loss{0.7} & 33.9\loss{0.2} & 74.2\loss{3.6} & \textbf{53.9}\same & 88.9\gain{0.4} & $7.3\!\times\!10^{17}$\flopred{56.4}\\
& \ras{}     & \textbf{81.9}\gain{0.8} & \textbf{96.6}\gain{0.2} & \textbf{49.3}\gain{0.5} & \textbf{78.7}\gain{0.4} & \textbf{34.3}\gain{0.2} & \textbf{77.8}\same & 53.8\loss{0.1} & \textbf{89.2}\gain{0.7} & $8.4\!\times\!10^{17}$\flopred{49.8}\\
\midrule
\rowcolor{TableGray}
\multicolumn{11}{c}{\textbf{MiMo-7B-Base}}\\
Base & Zero-shot & 53.2 & 96.8 & 44.1 & 82.7 & 33.7 & 86.9 & 54.3 & 86.2 & --\\
\midrule
\multirow{3}{*}{$8\!\rightarrow\!4$}
& Full update & 86.8 & 97.6 & 56.7 & 83.1 & 43.8 & 85.4 & \textbf{58.4} & \textbf{85.4} & $3.1\!\times\!10^{18}$\\
& MaxVar      & 86.9\gain{0.1} & 96.6\loss{1.0} & 56.4\loss{0.3} & 83.1\same & 44.2\gain{0.4} & 87.4\gain{2.0} & 58.1\loss{0.3} & 85.3\loss{0.1} & $1.5\!\times\!10^{18}$\flopred{51.6}\\
& \ras{}     & \textbf{87.5}\gain{0.7} & \textbf{97.8}\gain{0.2} & \textbf{57.6}\gain{0.9} & \textbf{83.8}\gain{0.7} & \textbf{45.5}\gain{1.7} & \textbf{87.9}\gain{2.5} & 58.3\loss{0.1} & 85.2\loss{0.2} & $1.4\!\times\!10^{18}$\flopred{55.5}\\
\midrule
\multirow{3}{*}{$16\!\rightarrow\!8$}
& Full update & 87.3 & 97.6 & 57.3 & 83.8 & 44.9 & 86.4 & 59.3 & \textbf{86.6} & $6.3\!\times\!10^{18}$\\
& MaxVar      & 87.0\loss{0.3} & 98.0\gain{0.4} & 57.2\loss{0.1} & 82.0\loss{1.8} & 44.7\loss{0.2} & 84.3\loss{2.1} & 58.8\loss{0.5} & 83.6\loss{3.0} & $3.1\!\times\!10^{18}$\flopred{50.8}\\
& \ras{}     & \textbf{88.3}\gain{1.0} & \textbf{98.4}\gain{0.8} & \textbf{58.1}\gain{0.8} & \textbf{84.2}\gain{0.4} & \textbf{45.9}\gain{1.0} & \textbf{86.9}\gain{0.5} & \textbf{59.5}\gain{0.2} & 86.0\loss{0.6} & $2.9\!\times\!10^{18}$\flopred{54.3}\\
\bottomrule
\end{tabular}}
\end{table*}

\begin{table*}[t]
\centering
\scriptsize
\renewcommand{\arraystretch}{1.05}
\caption{Main code-generation results across base models and rollout-to-update regimes. Base checkpoints are shared across regimes and reported once. Green and red superscripts denote absolute increases and decreases relative to Full update; gray FLOP superscripts denote relative compute reductions. FLOPs count the actor\textquotesingle s forward and backward operations during updates. Bold marks the best results per model and regime, including ties. Values and scientific-notation coefficients are rounded to one~decimal~place.}
\label{tab:code-main-results}
\begin{tabular*}{\textwidth}{@{\extracolsep{\fill}}llccccc@{}}
\toprule
Regime & Method
& \multicolumn{2}{c}{MBPP+}
& \multicolumn{2}{c}{HumanEval+}
& Actor update\\
\cmidrule(lr){3-4}\cmidrule(lr){5-6}
& & Avg@16 & Pass@16 & Avg@16 & Pass@16 & FLOPs\\
\midrule
\rowcolor{TableGray}\multicolumn{7}{c}{\textbf{Qwen3-4B-Base}}\\
Base & Zero-shot & 58.4 & 81.0 & 66.6 & 93.3 & --\\
\midrule
\multirow{3}{*}{$8\!\rightarrow\!4$}
& Full update & 59.4 & 80.4 & 68.4 & 92.1 & $1.9\!\times\!10^{17}$\\
& MaxVar      & 58.6\loss{0.8} & 82.0\gain{1.6} & 68.2\loss{0.2} & 90.9\loss{1.2} & $9.1\!\times\!10^{16}$\flopred{51.5}\\
& \ras{}     & \textbf{59.5}\gain{0.1} & \textbf{82.5}\gain{2.1} & \textbf{68.7}\gain{0.3} & \textbf{93.3}\gain{1.2} & $9.3\!\times\!10^{16}$\flopred{50.0}\\
\midrule
\multirow{3}{*}{$16\!\rightarrow\!8$}
& Full update & 59.2 & 81.5 & 69.3 & \textbf{94.5} & $3.8\!\times\!10^{17}$\\
& MaxVar      & 59.3\gain{0.1} & 79.4\loss{2.1} & 67.9\loss{1.4} & 92.1\loss{2.4} & $1.8\!\times\!10^{17}$\flopred{52.2}\\
& \ras{}     & \textbf{59.5}\gain{0.3} & \textbf{81.7}\gain{0.2} & \textbf{69.8}\gain{0.5} & 93.9\loss{0.6} & $1.8\!\times\!10^{17}$\flopred{52.4}\\
\midrule
\rowcolor{TableGray}\multicolumn{7}{c}{\textbf{MiMo-7B-Base}}\\
Base & Zero-shot & 58.9 & 78.0 & 77.1 & 93.9 & --\\
\midrule
\multirow{3}{*}{$8\!\rightarrow\!4$}
& Full update & 59.6 & 78.0 & 77.9 & 94.5 & $1.5\!\times\!10^{18}$\\
& MaxVar      & 59.7\gain{0.1} & \textbf{78.6}\gain{0.6} & 78.6\gain{0.7} & \textbf{95.1}\gain{0.6} & $7.1\!\times\!10^{17}$\flopred{52.0}\\
& \ras{}     & \textbf{59.9}\gain{0.3} & 78.0\same & \textbf{78.7}\gain{0.8} & \textbf{95.1}\gain{0.6} & $6.8\!\times\!10^{17}$\flopred{54.3}\\
\midrule
\multirow{3}{*}{$16\!\rightarrow\!8$}
& Full update & 59.8 & 78.6 & 78.5 & 92.7 & $3.0\!\times\!10^{18}$\\
& MaxVar      & 60.0\gain{0.2} & 77.8\loss{0.8} & 78.6\gain{0.1} & 93.3\gain{0.6} & $1.4\!\times\!10^{18}$\flopred{52.6}\\
& \ras{}     & \textbf{60.9}\gain{1.1} & \textbf{78.8}\gain{0.2} & \textbf{79.3}\gain{0.8} & \textbf{94.5}\gain{1.8} & $1.4\!\times\!10^{18}$\flopred{54.5}\\
\bottomrule
\end{tabular*}
\end{table*}

\begin{table*}[t]
\centering
\tiny
\setlength{\tabcolsep}{3.1pt}
\caption{Selection-signal ablations across both base models. Green and red superscripts denote absolute increases and decreases relative to Full update; gray FLOP superscripts denote relative compute reductions. FLOPs denote floating-point operations for the actor\textquotesingle s forward and backward passes during updates. Random-half, Lowest-rubric, and \ras{} share the same half-size update budget and binary verifier. Bold denotes the best result within each model and regime, including ties. Scores, differences, percentage reductions, and scientific-notation FLOP coefficients are rounded to one decimal place.}
\label{tab:selection-ablation}
\resizebox{\textwidth}{!}{
\begin{tabular}{llcc cc cc cc c}
\toprule
\multirow{2}{*}{Regime} & \multirow{2}{*}{Method} & \multicolumn{2}{c}{MATH-500} & \multicolumn{2}{c}{Minerva Math} & \multicolumn{2}{c}{GPQA-Diamond} & \multicolumn{2}{c}{MuSR} & \multicolumn{1}{c}{Actor update}\\
\cmidrule(lr){3-4}\cmidrule(lr){5-6}\cmidrule(lr){7-8}\cmidrule(lr){9-10}
& & Avg@32 & Pass@32 & Avg@32 & Pass@32 & Avg@8 & Pass@8 & Avg@8 & Pass@8 & FLOPs\\
\midrule
\rowcolor{TableGray}\multicolumn{11}{c}{\textbf{Qwen3-4B-Base}}\\
\multirow{4}{*}{$8\!\rightarrow\!4$}
& Full update   & 77.2 & 96.6 & 47.2 & 80.1 & \textbf{34.2} & 79.8 & 53.1 & 87.6 & $7.1\!\times\!10^{17}$\\
& Random-half   & 73.6\loss{3.6} & 96.4\loss{0.2} & 46.0\loss{1.2} & 79.0\loss{1.1} & 33.3\loss{0.9} & 74.7\loss{5.1} & 52.1\loss{1.0} & 86.2\loss{1.4} & $3.4\!\times\!10^{17}$\flopred{52.4}\\
& Lowest-rubric & 70.7\loss{6.5} & 95.6\loss{1.0} & 44.0\loss{3.2} & 75.4\loss{4.7} & 34.1\loss{0.1} & 76.8\loss{3.0} & 52.9\loss{0.2} & 87.0\loss{0.6} & $2.6\!\times\!10^{17}$\flopred{63.6}\\
& \ras{}       & \textbf{80.1}\gain{2.9} & \textbf{96.8}\gain{0.2} & \textbf{47.6}\gain{0.4} & \textbf{80.9}\gain{0.8} & 33.9\loss{0.3} & \textbf{80.3}\gain{0.5} & \textbf{53.6}\gain{0.5} & \textbf{88.0}\gain{0.4} & $3.7\!\times\!10^{17}$\flopred{47.6}\\
\midrule
\multirow{4}{*}{$16\!\rightarrow\!8$}
& Full update   & 81.1 & 96.4 & 48.8 & 78.3 & 34.1 & \textbf{77.8} & \textbf{53.9} & 88.5 & $1.7\!\times\!10^{18}$\\
& Random-half   & 77.6\loss{3.5} & 96.2\loss{0.2} & 47.4\loss{1.4} & \textbf{79.4}\gain{1.1} & 33.9\loss{0.2} & 75.3\loss{2.5} & 53.5\loss{0.4} & 88.2\loss{0.3} & $7.3\!\times\!10^{17}$\flopred{56.7}\\
& Lowest-rubric & 71.6\loss{9.5} & 94.8\loss{1.6} & 44.8\loss{4.0} & 78.7\gain{0.4} & 34.0\loss{0.1} & 75.3\loss{2.5} & 53.3\loss{0.6} & \textbf{89.2}\gain{0.7} & $5.3\!\times\!10^{17}$\flopred{68.3}\\
& \ras{}       & \textbf{81.9}\gain{0.8} & \textbf{96.6}\gain{0.2} & \textbf{49.3}\gain{0.5} & 78.7\gain{0.4} & \textbf{34.3}\gain{0.2} & \textbf{77.8}\same & 53.8\loss{0.1} & \textbf{89.2}\gain{0.7} & $8.4\!\times\!10^{17}$\flopred{49.8}\\
\midrule
\rowcolor{TableGray}\multicolumn{11}{c}{\textbf{MiMo-7B-Base}}\\
\multirow{4}{*}{$8\!\rightarrow\!4$}
& Full update   & 86.8 & 97.6 & 56.7 & 83.1 & 43.8 & 85.4 & \textbf{58.4} & \textbf{85.4} & $3.1\!\times\!10^{18}$\\
& Random-half   & 87.0\gain{0.2} & 97.6\same & 57.1\gain{0.4} & 82.7\loss{0.4} & 44.4\gain{0.6} & 84.3\loss{1.1} & 58.0\loss{0.4} & 84.7\loss{0.7} & $1.6\!\times\!10^{18}$\flopred{49.0}\\
& Lowest-rubric & 86.6\loss{0.2} & 97.2\loss{0.4} & 56.8\gain{0.1} & 82.4\loss{0.7} & 44.6\gain{0.8} & 87.4\gain{2.0} & 58.0\loss{0.4} & 85.2\loss{0.2} & $1.6\!\times\!10^{18}$\flopred{49.5}\\
& \ras{}       & \textbf{87.5}\gain{0.7} & \textbf{97.8}\gain{0.2} & \textbf{57.6}\gain{0.9} & \textbf{83.8}\gain{0.7} & \textbf{45.5}\gain{1.7} & \textbf{87.9}\gain{2.5} & 58.3\loss{0.1} & 85.2\loss{0.2} & $1.4\!\times\!10^{18}$\flopred{55.5}\\
\midrule
\multirow{4}{*}{$16\!\rightarrow\!8$}
& Full update   & 87.3 & 97.6 & 57.3 & 83.8 & 44.9 & 86.4 & 59.3 & \textbf{86.6} & $6.3\!\times\!10^{18}$\\
& Random-half   & 86.9\loss{0.4} & 97.4\loss{0.2} & 57.3\same & \textbf{84.2}\gain{0.4} & 44.1\loss{0.8} & 84.8\loss{1.6} & 58.5\loss{0.8} & 83.5\loss{3.1} & $3.1\!\times\!10^{18}$\flopred{50.5}\\
& Lowest-rubric & 86.9\loss{0.4} & 97.8\gain{0.2} & 56.7\loss{0.6} & 82.7\loss{1.1} & 44.7\loss{0.2} & 83.8\loss{2.6} & 57.7\loss{1.6} & 85.4\loss{1.2} & $3.3\!\times\!10^{18}$\flopred{46.8}\\
& \ras{}       & \textbf{88.3}\gain{1.0} & \textbf{98.4}\gain{0.8} & \textbf{58.1}\gain{0.8} & \textbf{84.2}\gain{0.4} & \textbf{45.9}\gain{1.0} & \textbf{86.9}\gain{0.5} & \textbf{59.5}\gain{0.2} & 86.0\loss{0.6} & $2.9\!\times\!10^{18}$\flopred{54.3}\\
\bottomrule
\end{tabular}}
\end{table*}

\begin{table*}[t]
\centering
\scriptsize
\renewcommand{\arraystretch}{1.05}
\caption{Code-generation selection ablations across base models and rollout-to-update regimes. Green and red superscripts denote absolute increases and decreases relative to Full update; gray FLOP superscripts denote relative compute reductions. FLOPs count the actor\textquotesingle s forward and backward operations during updates. Random-half, Lowest-rubric, and \ras{} use the same half-size update budget. Scores, differences, percentage reductions, and scientific-notation coefficients are rounded to one decimal place.}
\label{tab:code-selection-ablation}
\begin{tabular*}{\textwidth}{@{\extracolsep{\fill}}llccccc@{}}
\toprule
Regime & Method
& \multicolumn{2}{c}{MBPP+}
& \multicolumn{2}{c}{HumanEval+}
& Actor update\\
\cmidrule(lr){3-4}\cmidrule(lr){5-6}
& & Avg@16 & Pass@16 & Avg@16 & Pass@16 & FLOPs\\
\midrule
\rowcolor{TableGray}\multicolumn{7}{c}{\textbf{Qwen3-4B-Base}}\\
\multirow{4}{*}{$8\!\rightarrow\!4$}
& Full update   & 59.4 & 80.4 & 68.4 & 92.1 & $1.9\!\times\!10^{17}$\\
& Random-half   & 59.3\loss{0.1} & 81.2\gain{0.8} & 66.7\loss{1.7} & \textbf{93.3}\gain{1.2} & $9.7\!\times\!10^{16}$\flopred{48.3}\\
& Lowest-rubric & 59.0\loss{0.4} & 81.7\gain{1.3} & 67.4\loss{1.0} & 92.7\gain{0.6} & $8.9\!\times\!10^{16}$\flopred{52.2}\\
& \ras{}       & \textbf{59.5}\gain{0.1} & \textbf{82.5}\gain{2.1} & \textbf{68.7}\gain{0.3} & \textbf{93.3}\gain{1.2} & $9.3\!\times\!10^{16}$\flopred{50.0}\\
\midrule
\multirow{4}{*}{$16\!\rightarrow\!8$}
& Full update   & 59.2 & 81.5 & 69.3 & \textbf{94.5} & $3.8\!\times\!10^{17}$\\
& Random-half   & 58.9\loss{0.3} & \textbf{82.5}\gain{1.0} & 67.7\loss{1.6} & 93.3\loss{1.2} & $1.9\!\times\!10^{17}$\flopred{49.3}\\
& Lowest-rubric & 58.8\loss{0.4} & 81.5\same & 67.6\loss{1.7} & 92.1\loss{2.4} & $1.8\!\times\!10^{17}$\flopred{52.1}\\
& \ras{}       & \textbf{59.5}\gain{0.3} & 81.7\gain{0.2} & \textbf{69.8}\gain{0.5} & 93.9\loss{0.6} & $1.8\!\times\!10^{17}$\flopred{52.4}\\
\midrule
\rowcolor{TableGray}\multicolumn{7}{c}{\textbf{MiMo-7B-Base}}\\
\multirow{4}{*}{$8\!\rightarrow\!4$}
& Full update   & 59.6 & \textbf{78.0} & 77.9 & 94.5 & $1.5\!\times\!10^{18}$\\
& Random-half   & 59.6\same & 77.2\loss{0.8} & 77.9\same & 92.7\loss{1.8} & $7.2\!\times\!10^{17}$\flopred{51.9}\\
& Lowest-rubric & 59.2\loss{0.4} & 77.8\loss{0.2} & 77.5\loss{0.4} & 93.3\loss{1.2} & $7.0\!\times\!10^{17}$\flopred{52.9}\\
& \ras{}       & \textbf{59.9}\gain{0.3} & \textbf{78.0}\same & \textbf{78.7}\gain{0.8} & \textbf{95.1}\gain{0.6} & $6.8\!\times\!10^{17}$\flopred{54.3}\\
\midrule
\multirow{4}{*}{$16\!\rightarrow\!8$}
& Full update   & 59.8 & 78.6 & 78.5 & 92.7 & $3.0\!\times\!10^{18}$\\
& Random-half   & 59.6\loss{0.2} & 77.8\loss{0.8} & 78.8\gain{0.3} & 93.3\gain{0.6} & $1.4\!\times\!10^{18}$\flopred{51.5}\\
& Lowest-rubric & 59.6\loss{0.2} & 78.0\loss{0.6} & 77.9\loss{0.6} & 93.9\gain{1.2} & $1.4\!\times\!10^{18}$\flopred{52.9}\\
& \ras{}       & \textbf{60.9}\gain{1.1} & \textbf{78.8}\gain{0.2} & \textbf{79.3}\gain{0.8} & \textbf{94.5}\gain{1.8} & $1.4\!\times\!10^{18}$\flopred{54.5}\\
\bottomrule
\end{tabular*}
\end{table*}

\paragraph{Code generation results.}
Table~\ref{tab:code-main-results} shows that \ras{} achieves higher Avg@16 than both Full update and MaxVar on MBPP+ and HumanEval+ in all four model--regime settings. Against either baseline, Pass@16 improves in six of eight comparisons, ties once, and decreases once. Relative to Full, the exceptions are unchanged MBPP+ Pass@16 for MiMo at $8\!\rightarrow\!4$ and a 0.6-point HumanEval+ decrease for Qwen at $16\!\rightarrow\!8$; the largest gain is 2.1 points. These results demonstrate consistent gains in average code accuracy across models and rollout budgets.

\paragraph{Better trajectories at the same update budget.} Comparing $16\!\rightarrow\!8$ \ras{} with $8\!\rightarrow\!8$ Full update holds the number of updated trajectories at eight per prompt. \ras{} improves Avg@$k$ on all eight in-domain model--benchmark pairs by 0.1--4.7 points. Pass@$k$ improves in five comparisons and ties in two, with a 1.4-point decrease on Qwen Minerva Math. These results support quality selection from a larger candidate pool at a fixed trajectory budget, although generation cost and actor FLOPs can differ. The full comparison appears in Appendix~\ref{app:fixed-update}.

\paragraph{Stronger results with approximately half the actor computation.} Across mathematics and code, \ras{} reduces actor-update FLOPs by 47.6\%--55.5\% relative to Full update while retaining the full rollout budget. FLOPs count the actor's forward and backward passes during training. The consistent in-domain accuracy gains therefore come with approximately half the actor optimization compute. These results suggest that updating on more trajectories does not necessarily improve learning; trajectory quality also matters.

\subsection{Ablation Results}

\paragraph{Quality-based selection versus generic downsampling.}
Table~\ref{tab:selection-ablation} compares high-quality (\ras{}), low-quality (Lowest-rubric), and random (Random-half) correct-trajectory selection under matched update budgets, class-count rules, and length-matched negative selection. The variants differ only in correct-trajectory selection, with each policy generating its own on-policy rollouts.

\ras{} improves mathematical Avg@32 over both controls in all eight in-domain comparisons. On Qwen MATH-500, gains over Lowest-rubric reach 9.4 and 10.3 points at the two rollout budgets. Across the two benchmarks, mean gains over Lowest-rubric range from 0.9 to 7.4 points and over Random-half from 0.5 to 4.1 points. Pass@32 exceeds Lowest-rubric in seven comparisons and ties once. These results support selecting higher-quality trajectories over merely reducing the update-set size.

For code (Table~\ref{tab:code-selection-ablation}), \ras{} exceeds Lowest-rubric in both metrics across all eight comparisons, with mean Avg@16 gains of 0.9--1.5 points. It also exceeds Random-half in Avg@16 throughout and Pass@16 in six comparisons, with one tie and one decrease. High-quality selection therefore consistently improves average accuracy over both controls across domains.

\begin{figure*}[t]
    \centering
    \includegraphics[width=1.0\textwidth]{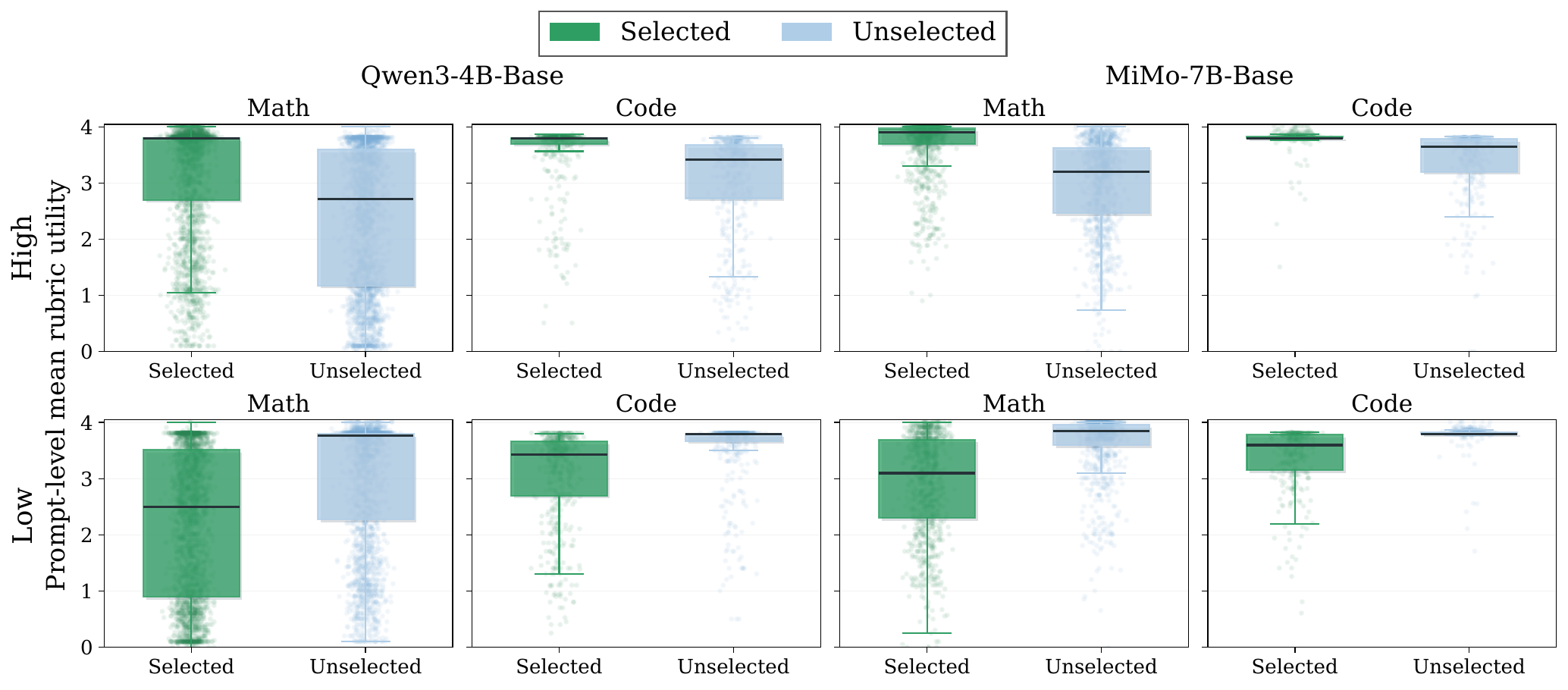}
    \caption{Prompt-level mean rubric utility of selected and unselected verifier-correct trajectories across eight mathematical and code training runs, each using 16 rollouts per prompt. High-rubric selection retains higher-scoring trajectories, whereas Lowest-rubric selection reverses this preference for Qwen3-4B-Base and MiMo-7B-Base. The distributions show how selection changes the rubric-score composition of the data.}
    \label{fig:selection-quality}
\end{figure*}

\paragraph{Score distributions reveal quality enrichment.}
Figure~\ref{fig:selection-quality} compares prompt-level score distributions of selected and unselected correct trajectories. Mathematical scores span much of the 0--4 scale despite identical positive rewards. High selection raises selected-score medians and upper quartiles, whereas Low admits more lower-scoring responses. Code scores occupy a narrower range near the upper end. Execution tests may constrain behavior more strongly than answer checks, reducing reward-hacking opportunities while still permitting flawed reasoning. Cases in Appendix~\ref{app:cases} illustrate omitted steps and inconsistent reasoning despite identical positive rewards. These distributions confirm quality enrichment under High, whose training benefit is supported by the ablations. Dimension-level distributions appear in Appendix~\ref{app:dimension-distributions}.

\begin{figure*}[t]
    \centering
    \includegraphics[width=1.0\textwidth]{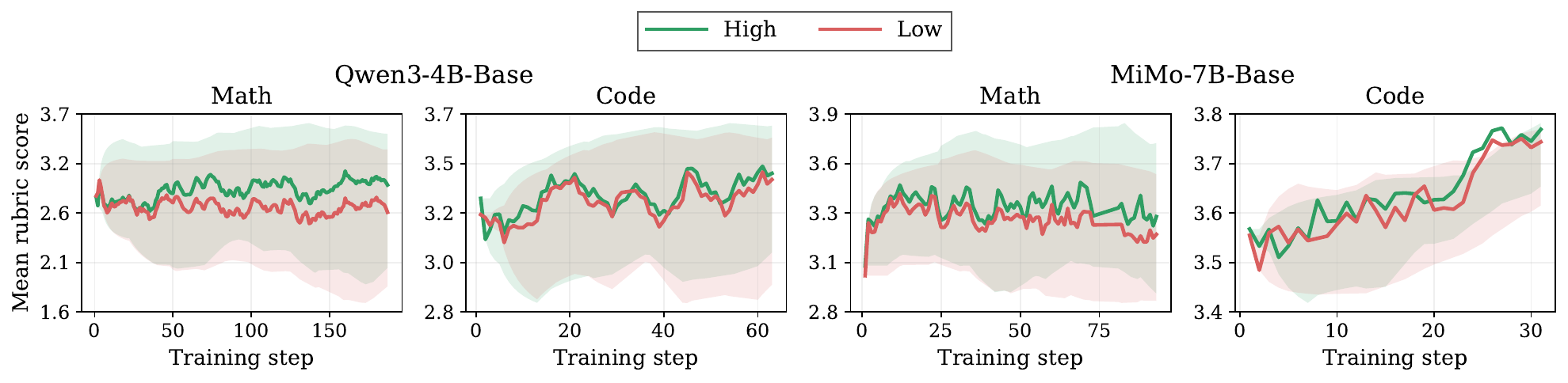}
    \caption{Changes in prompt-level mean rubric scores of verifier-correct responses throughout training. The panels compare High and Low selection for Qwen3-4B-Base and MiMo-7B-Base on mathematics and code, using 16 rollouts per prompt.}
    \label{fig:score-dynamics}
\end{figure*}

\paragraph{Quality differences persist during training.}
Figure~\ref{fig:score-dynamics} tracks prompt-level mean scores during training. High generally maintains higher mathematical scores than Low for both models. Code scores show an overall upward trend, with closer curves that sometimes cross and High finishing slightly above Low. As questions vary across steps, we focus on relative High--Low differences. These score differences are consistent with the downstream gains from higher-quality trajectory selection.

\begin{figure*}[t]
    \centering
    \includegraphics[width=1.0\textwidth]{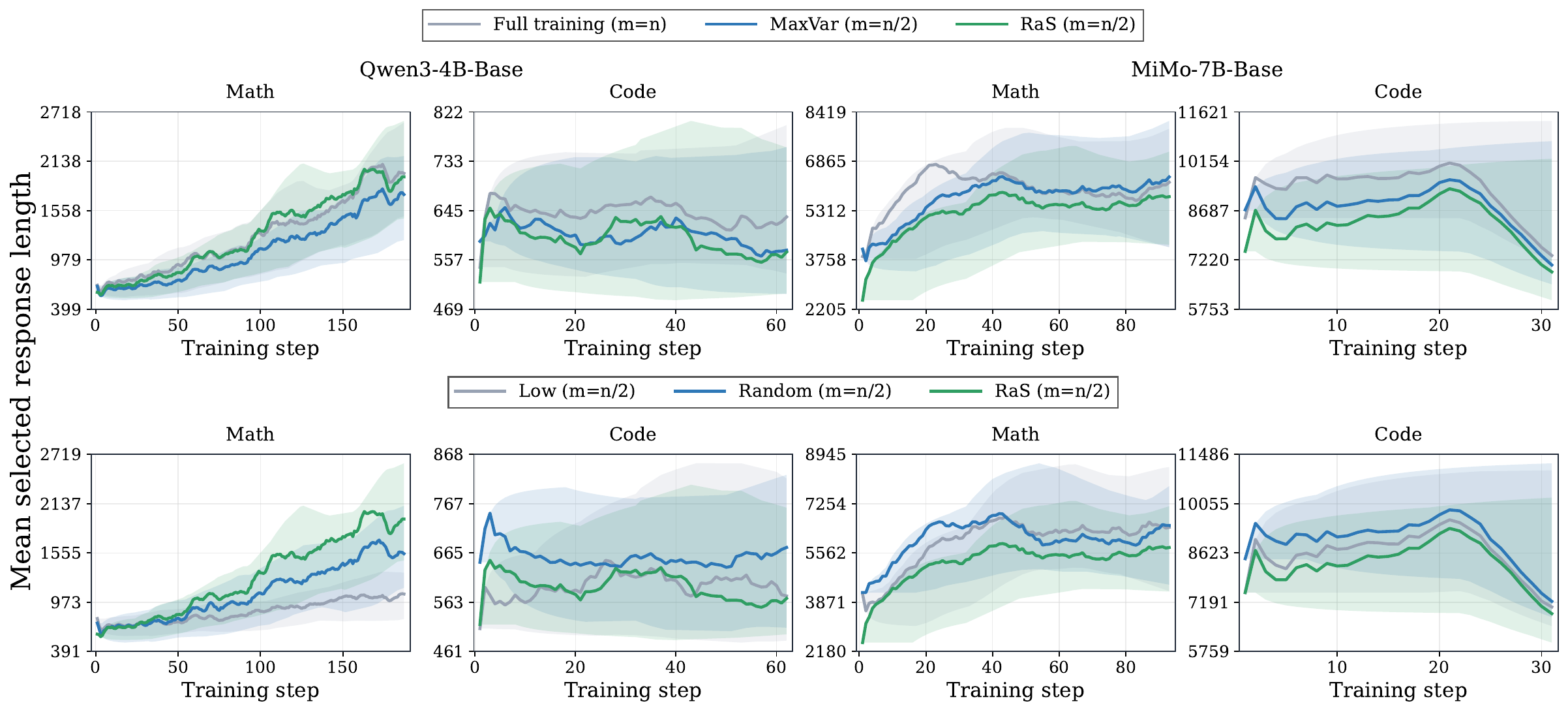}
    \caption{Mean selected response length over mathematical and code training steps with 16 rollouts per prompt. The upper row compares \ras{} with Full update and MaxVar; the lower row compares \ras{} with Random-half and Lowest-rubric. Length trends differ across models and domains despite the same rubric-guided selection procedure.}
    \label{fig:training-mean-length}
\end{figure*}

\paragraph{Process quality is not a fixed length preference.}
Figure~\ref{fig:training-mean-length} shows model-dependent length patterns. Qwen mathematical trajectories under \ras{} are comparable in length to Full, but longer than Low and usually longer than Random; MiMo trajectories are generally shorter than the baselines. Qwen code lengths finish near Low and below Random and Full. These patterns indicate no uniform length preference in quality-based selection. Evaluation lengths, averaged over $k$ responses per question and then across questions, increase in some Qwen settings but remain broadly similar for MiMo (Appendix~\ref{app:length}). Length can correlate with process quality, but this association does not establish causality. Score--length correlations and selection overlaps (Appendix~\ref{app:score-length}) show that length alone cannot reproduce rubric selection.

\subsection{Efficiency Analysis}

\begin{table*}[t]
\centering
\tiny
\setlength{\tabcolsep}{3.6pt}
\renewcommand{\arraystretch}{1.08}
\caption{Stage-wise efficiency comparison between Full update and \ras{}. Generation, actor-update, and amortized judge times are per-step means. End-to-end savings report the recorded Full-minus-\ras{} time difference per step and its percentage of Full time, including judging and other training overhead.}
\label{tab:efficiency-breakdown}
\resizebox{\textwidth}{!}{
\begin{tabular}{lllcrrrrr}
\toprule
\multirow{2}{*}{Domain} & \multirow{2}{*}{Model} & \multirow{2}{*}{Regime}
& \multirow{2}{*}{Method}
& \multicolumn{3}{c}{Mean time per step (s)}
& \multicolumn{2}{c}{End-to-end savings}\\
\cmidrule(lr){5-7}\cmidrule(lr){8-9}
& & & & Generation & Actor update & Judge & Time (s/step) & Reduction (\%)\\
\midrule
\multirow{8}{*}{Math}
& \multirow{4}{*}{Qwen3-4B}
& \multirow{2}{*}{$8\!\rightarrow\!4$}  & Full            & 122.3 & 57.0 & -- & -- & --\\
& &                                      & \ras{}         & 136.2 & 29.6 & 8.0 & 21.7 & 10.8\\
& & \multirow{2}{*}{$16\!\rightarrow\!8$} & Full          & 135.3 & 112.8 & -- & -- & --\\
& &                                      & \ras{}         & 148.5 & 57.0 & 9.7 & 58.9 & 20.5\\
\cmidrule(lr){2-9}
& \multirow{4}{*}{MiMo-7B}
& \multirow{2}{*}{$8\!\rightarrow\!4$}  & Full            & 304.7 & 171.1 & -- & -- & --\\
& &                                      & \ras{}         & 301.3 & 86.4 & 8.3 & 112.0 & 21.1\\
& & \multirow{2}{*}{$16\!\rightarrow\!8$} & Full          & 468.1 & 340.1 & -- & -- & --\\
& &                                      & \ras{}         & 444.3 & 172.4 & 13.1 & 239.9 & 26.3\\
\midrule
\multirow{8}{*}{Code}
& \multirow{4}{*}{Qwen3-4B}
& \multirow{2}{*}{$8\!\rightarrow\!4$}  & Full            & 122.7 & 62.2 & -- & -- & --\\
& &                                      & \ras{}         & 129.0 & 32.5 & 8.3 & 33.8 & 16.1\\
& & \multirow{2}{*}{$16\!\rightarrow\!8$} & Full          & 138.6 & 122.5 & -- & -- & --\\
& &                                      & \ras{}         & 157.1 & 62.6 & 10.6 & 61.6 & 20.2\\
\cmidrule(lr){2-9}
& \multirow{4}{*}{MiMo-7B}
& \multirow{2}{*}{$8\!\rightarrow\!4$}  & Full            & 341.8 & 191.6 & -- & -- & --\\
& &                                      & \ras{}         & 355.5 & 96.6 & 9.3 & 110.7 & 18.5\\
& & \multirow{2}{*}{$16\!\rightarrow\!8$} & Full          & 671.7 & 383.8 & -- & -- & --\\
& &                                      & \ras{}         & 702.0 & 188.7 & 11.2 & 225.7 & 19.2\\
\bottomrule
\end{tabular}}
\end{table*}

Table~\ref{tab:efficiency-breakdown} shows that \ras{} reduces actor-update time by 47.7\%--50.8\% across models and domains. Including rollout generation and judging, end-to-end training time decreases by 10.8\%--26.3\%. Generation-time variation and judge overhead offset part of the actor savings, but half-size updates consistently improve practical efficiency alongside performance across all eight experimental settings.

Judging takes 8.0--13.1 seconds per step, included in end-to-end times for both models and domains. Beyond actor updates, reduced old-policy log-probability computation and sequence handling may provide additional savings, alongside generation-time differences. Token usage and estimated input costs appear in Appendix~\ref{app:cost}.

\section{Discussion}
\label{sec:discussion}

\subsection{Judge Reliability and Practical Overhead}

Repeated scoring and GPT-6.1~Sol audits support the selection signal's stability and reasonableness, although judges may miss subtle errors, favor familiar styles, or disagree on ambiguous steps. Targeted human audits could identify these issues as the policy evolves. API fees scale with token usage, while batching, concurrency, and overlapping judging with rollout processing could further reduce latency beyond the current end-to-end savings. Supporting cases and cost estimates appear in Appendices~\ref{app:cases} and~\ref{app:cost}.

\subsection{More Precise and Adaptive Rubrics}

Our rubrics use fixed dimensions, weights, and discrete score anchors. Finer criteria could distinguish unsupported transitions, ineffective verification, and successful recovery more precisely when code scores concentrate near the upper end. Task-specific subcriteria and calibrated weights could improve discrimination, while dimension scores could support adaptation to changing policy weaknesses. Evaluating these refinements jointly with scoring consistency and cost would guide practical rubric design.

\subsection{Broader Tasks and Multimodal Extensions}

Our evidence covers two models and verifiable mathematical and code tasks. Extending selection to scientific reasoning, tool use, and agent trajectories requires task-appropriate criteria and verifiers. Multimodal applications could assess visual grounding, consistency between image evidence and textual reasoning, and the validity of action sequences. A key direction is to evaluate how task-specific rubric preferences guide learning in these domains, particularly when outcome verification is incomplete.

\section{Conclusion}

\ras{} shows that trajectories receiving the same positive verifier reward need not provide equal training utility. Prioritizing higher-quality reasoning through explicit, task-adaptable rubrics improves what the policy learns from while preserving binary rewards and approximately maintaining group-relative advantage estimates. Trajectory selection provides a flexible interface for translating human- or task-defined quality preferences beyond final-answer correctness into effective and efficient policy updates. Reducing exposure to flawed reasoning offers a route toward mitigating outcome reward hacking and building more trustworthy RL systems. This selection principle could extend to more diverse and complex open-ended tasks, with rubrics guiding reliable trajectory selection even when outcomes admit no single verifiable answer.

\clearpage
\bibliography{custom}

@article{guo2025deepseek,
  title={Deepseek-r1: Incentivizing reasoning capability in llms via reinforcement learning},
  author={Guo, Daya and Yang, Dejian and Zhang, Haowei and Song, Junxiao and Wang, Peiyi and Zhu, Qihao and Xu, Runxin and Zhang, Ruoyu and Ma, Shirong and Bi, Xiao and others},
  journal={arXiv preprint arXiv:2501.12948},
  year={2025}
}

@article{team2026kimi,
  title={Kimi k3: Open frontier intelligence},
  author={Team, Kimi and Bai, Tongtong and Bai, Yifan and Bao, Yiping and Cai, Jianfeng and Cai, Xinyuan and Cao, Peizhou and Cao, Yuxuan and Chai, Ziwei and Charles, Y and others},
  journal={arXiv preprint arXiv:2607.24653},
  year={2026}
}

@article{yang2025qwen3,
  title={Qwen3 technical report},
  author={Yang, An and Li, Anfeng and Yang, Baosong and Zhang, Beichen and Hui, Binyuan and Zheng, Bo and Yu, Bowen and Gao, Chang and Huang, Chengen and Lv, Chenxu and others},
  journal={arXiv preprint arXiv:2505.09388},
  year={2025}
}

@article{qiao2026mimo,
  title={MiMo-V2. 6: Scaling reinforcement learning towards self-improvement},
  author={Qiao, Zongming and Hua, Ziyue and Ou, Zirui and Yue, Zihao and Jiang, Zihan and Huang, Zhuo and Chen, Zhiyang and Zheng, Zhixian and Xu, Zhipeng and Ma, Zhengrui and others},
  journal={arXiv preprint arXiv:2610.11959},
  year={2026}
}

@inproceedings{yuan2026curing,
  title={Curing miracle steps in LLM mathematical reasoning with rubric rewards},
  author={Yuan, Youliang and Mang, Qiuyang and Chen, Jingbang and Wan, Hong and Liu, Xiaoyuan and Xu, Junjielong and Huang, Jen-tse and Wang, Wenxuan and Jiao, Wenxiang and He, Pinjia},
  booktitle={Proceedings of the 64th Annual Meeting of the Association for Computational Linguistics (Volume 1: Long Papers)},
  pages={18556--18577},
  year={2026}
}

@article{ye2025beyond,
  title={Beyond correctness: Harmonizing process and outcome rewards through rl training},
  author={Ye, Chenlu and Yu, Zhou and Zhang, Ziji and Chen, Hao and Sadagopan, Narayanan and Huang, Jing and Zhang, Tong and Beniwal, Anurag},
  journal={arXiv preprint arXiv:2509.03403},
  year={2025}


}

@article{yu2026outcome,
  title={Outcome Rewards Do Not Guarantee Verifiable or Causally Important Reasoning},
  author={Yu, Qinan and Tartaglini, Alexa and Hase, Peter and Guestrin, Carlos and Potts, Christopher},
  journal={arXiv preprint arXiv:2604.22074},
  year={2026}
}

@article{xu2025not,
  title={Not all rollouts are useful: Down-sampling rollouts in llm reinforcement learning},
  author={Xu, Yixuan Even and Savani, Yash and Fang, Fei and Kolter, J Zico},
  journal={arXiv preprint arXiv:2504.13818},
  year={2025}
}

@inproceedings{xu2026prune,
  title={Prune as you generate: Online rollout pruning for faster and better rlvr},
  author={Xu, Haobo and Chen, Sirui and Qiu, Ruizhong and Yan, Yuchen and Luo, Chen and Cheng, Monica Xiao and He, Jingrui and Tong, Hanghang},
  booktitle={Proceedings of the 64th Annual Meeting of the Association for Computational Linguistics (Volume 1: Long Papers)},
  pages={13876--13893},
  year={2026}
}

@article{tan2026understanding,
  title={Understanding data influence in reinforcement finetuning},
  author={Tan, Haoru and Wu, Xiuzhe and Wu, Sitong and Zhang, Shaofeng and Chen, Yanfeng and Sun, Xingwu and Shen, Jeanne and Qi, Xiaojuan},
  journal={Advances in Neural Information Processing Systems},
  volume={38},
  pages={38766--38789},
  year={2026}
}

@article{yu2026dapo,
  title={Dapo: An open-source llm reinforcement learning system at scale},
  author={Yu, Qiying and Zhang, Zheng and Zhu, Ruofei and Yuan, Yufeng and Zuo, Xiaochen and Yue, Yu and Dai, Weinan and Fan, Tiantian and Liu, Gaohong and Liu, Lingjun and others},
  journal={Advances in Neural Information Processing Systems},
  volume={38},
  pages={113222--113244},
  year={2026}
}

@article{liu2025understanding,
  title={Understanding r1-zero-like training: A critical perspective},
  author={Liu, Zichen and Chen, Changyu and Li, Wenjun and Qi, Penghui and Pang, Tianyu and Du, Chao and Lee, Wee Sun and Lin, Min},
  journal={arXiv preprint arXiv:2503.20783},
  year={2025}






}

@article{luo2024improve,
  title={Improve mathematical reasoning in language models by automated process supervision},
  author={Luo, Liangchen and Liu, Yinxiao and Liu, Rosanne and Phatale, Samrat and Guo, Meiqi and Lara, Harsh and Li, Yunxuan and Shu, Lei and Zhu, Yun and Meng, Lei and others},
  journal={arXiv preprint arXiv:2406.06592},
  year={2024}
}

@inproceedings{gunjal2026rubrics,
  title={Rubrics as rewards: Reinforcement learning beyond verifiable domains},
  author={Gunjal, Anisha and Wang, Anthony and Lau, Elaine and Nath, Vaskar and He, Yunzhong and Liu, Bing and Hendryx, Sean},
  booktitle={International Conference on Learning Representations},
  volume={2026},
  pages={127924--127945},
  year={2026}
}

@article{xie2026step,
  title={Step-wise rubric rewards for llm reasoning},
  author={Xie, Weichu and Zhao, Haozhe and Liu, Wenpu and Zhu, Yongfu and Chen, Liang and Ye, Minghao and Chen, Zirong and Xu, Yuqi and Dong, Shuai and Wang, Ziyue and others},
  journal={arXiv preprint arXiv:2605.17291},
  year={2026}
}

@article{li2025enhancing,
  title={Enhancing reasoning through process supervision with monte carlo tree search},
  author={Li, Shuangtao and Dong, Shuaihao and Luan, Kexin and Di, Xinhan and Ding, Chaofan},
  journal={arXiv preprint arXiv:2501.01478},
  year={2025}
}

@article{tan2026papo,
  title={PAPO: Stabilizing Rubric Integration Training via Decoupled Advantage Normalization},
  author={Tan, Zelin and Yu, Zhouliang and Lin, Bohan and Geng, Zijie and Geng, Hejia and Zhang, Yudong and Zhang, Mulei and Chen, Yang and Hu, Shuyue and Yin, Zhenfei and others},
  journal={arXiv preprint arXiv:2603.26535},
  year={2026}
}

@article{zheng2026act,
  title={Act only when it pays: Efficient reinforcement learning for llm reasoning via selective rollouts},
  author={Zheng, Haizhong and Zhou, Yang and Bartoldson, Brian and Kailkhura, Bhavya and Lai, Fan and Zhao, Jiawei and Chen, Beidi},
  journal={Advances in Neural Information Processing Systems},
  volume={38},
  pages={124321--124346},
  year={2026}



}

@article{xu2026deepseek,
  title={Deepseek-v4. 1-flash: Pushing the limits of kv cache compression},
  author={Xu, Anyi and Li, B and Lin, Bangcai and Xue, Bing and Xian, BingCheng and Xu, Bingzheng and Wu, Bochao and Zhang, Bowei and Deng, Boyi and Yu, CC and others},
  journal={arXiv preprint arXiv:2609.19969},
  year={2026}



}

@article{li2026rlvr,
  title={{RLVR}$^2$: Reinforcement Learning with Verifiable Rubric-based Ranking},
  author={Li, Hao and Zhang, Zhengkun and Hu, Gangqiang and Zhang, Zhen and Gao, Yude and Dai, Dai and Liu, Jing},
  journal={arXiv preprint arXiv:2609.23457},
  year={2026}
}

@article{xiaomi2025mimo,
  title={MiMo: Unlocking the Reasoning Potential of Language Model--From Pretraining to Posttraining},
  author={Xiaomi, LLM and Xia, Bingquan and Shen, Bowen and Zhu, Dawei and Zhang, Di and Wang, Gang and Zhang, Hailin and Liu, Huaqiu and Xiao, Jiebao and Dong, Jinhao and others},
  journal={arXiv preprint arXiv:2505.07608},
  year={2025}
}

@article{chen2025lspo,
  title={Lspo: Length-aware dynamic sampling for policy optimization in llm reasoning},
  author={Chen, Weizhe and Koenig, Sven and Dilkina, Bistra},
  journal={arXiv preprint arXiv:2510.01459},
  year={2025}
}

@article{cui2026learning,
  title={Learning-Zone Energy: Online Data Selection for Efficient RL Post-Training},
  author={Cui, Peng and Yang, Boyao and Zhu, Jun},
  journal={arXiv preprint arXiv:2605.17003},
  year={2026}
}

@article{hendrycks2021measuring,
  title={Measuring mathematical problem solving with the math dataset},
  author={Hendrycks, Dan and Burns, Collin and Kadavath, Saurav and Arora, Akul and Basart, Steven and Tang, Eric and Song, Dawn and Steinhardt, Jacob},
  journal={arXiv preprint arXiv:2103.03874},
  year={2021}
}

@article{lewkowycz2022solving,
  title={Solving quantitative reasoning problems with language models},
  author={Lewkowycz, Aitor and Andreassen, Anders and Dohan, David and Dyer, Ethan and Michalewski, Henryk and Ramasesh, Vinay and Slone, Ambrose and Anil, Cem and Schlag, Imanol and Gutman-Solo, Theo and others},
  journal={Advances in neural information processing systems},
  volume={35},
  pages={3843--3857},
  year={2022}
}

@inproceedings{sprague2024musr,
  title={Musr: Testing the limits of chain-of-thought with multistep soft reasoning},
  author={Sprague, Zayne and Ye, Xi and Bostrom, Kaj and Chaudhuri, Swarat and Durrett, Greg},
  booktitle={International Conference on Learning Representations},
  volume={2024},
  pages={14670--14728},
  year={2024}
}

@article{rein2023gpqa,
  title={Gpqa: A graduate-level google-proof q\&a benchmark},
  author={Rein, David and Hou, Betty Li and Stickland, Asa Cooper and Petty, Jackson and Pang, Richard Yuanzhe and Dirani, Julien and Michael, Julian and Bowman, Samuel R},
  journal={arXiv preprint arXiv:2311.12022},
  year={2023}
}

@article{chen2021evaluating,
  title={Evaluating Large Language Models Trained on Code},
  author={Chen, Mark and Tworek, Jerry and Jun, Heewoo and Yuan, Qiming and Pinto, Henrique Ponde de Oliveira and Kaplan, Jared and Edwards, Harri and Burda, Yuri and Joseph, Nicholas and Brockman, Greg and others},
  journal={arXiv preprint arXiv:2107.03374},
  year={2021},
  url={https://arxiv.org/abs/2107.03374}
}

@inproceedings{liu2023evalplus,
  title={Is Your Code Generated by {ChatGPT} Really Correct? Rigorous Evaluation of Large Language Models for Code Generation},
  author={Liu, Jiawei and Xia, Chunqiu Steven and Wang, Yuyao and Zhang, Lingming},
  booktitle={Advances in Neural Information Processing Systems},
  volume={36},
  year={2023},
  url={https://arxiv.org/abs/2305.01210}
}

@article{li2023taco,
  title={{TACO}: Topics in Algorithmic {COde} Generation Dataset},
  author={Li, Rongao and Fu, Jie and Zhang, Bo-Wen and Huang, Tao and Sun, Zhihong and Lyu, Chen and Liu, Guang and Jin, Zhi and Li, Ge},
  journal={arXiv preprint arXiv:2312.14852},
  year={2023},
  url={https://arxiv.org/abs/2312.14852}
}

@article{chen2026cobalt,
  title={{COBALT}: Contextual Bandit Learning with Offline Trajectories for Multi-Turn Code Generation},
  author={Chen, Ziru and Chen, Dongdong and Jin, Ruinan and Liang, Yingbin and Xie, Yujia and Sun, Huan},
  journal={arXiv preprint arXiv:2602.03806},
  year={2026},
  url={https://arxiv.org/abs/2602.03806}
}

@inproceedings{evalperf,
  title = {Evaluating Language Models for Efficient Code Generation},
  author = {Liu, Jiawei and Xie, Songrun and Wang, Junhao and Wei, Yuxiang and Ding, Yifeng and Zhang, Lingming},
  booktitle = {First Conference on Language Modeling},
  year = {2024},
  url = {https://openreview.net/forum?id=IBCBMeAhmC},
}

@article{ding2026prpo,
  title = {{PRPO}: Aligning Process Reward with Outcome Reward in Policy Optimization},
  author = {Ding, Ruiyi and Lv, Yongxuan and Meng, Xianhui and Song, Jiahe and Wang, Chao and Jiang, Chen and Cheng, Yuan},
  journal = {arXiv preprint arXiv:2601.07182},
  year = {2026}
}

@inproceedings{lightman2024let,
  title = {Let's Verify Step by Step},
  author = {Lightman, Hunter and Kosaraju, Vineet and Burda, Yuri and Edwards, Harrison and Baker, Bowen and Lee, Teddy and Leike, Jan and Schulman, John and Sutskever, Ilya and Cobbe, Karl},
  booktitle = {International Conference on Learning Representations},
  year = {2024}
}

@article{guo2025right,
  title = {Right Is Not Enough: The Pitfalls of Outcome Supervision in Training {LLMs} for Math Reasoning},
  author = {Guo, Jiaxing and Yang, Wenjie and Zhang, Shengzhong and Xu, Tongshan and Du, Lun and Zheng, Da and Huang, Zengfeng},
  journal = {arXiv preprint arXiv:2506.06877},
  year = {2025}
}

@article{arcuschin2025chain,
  title = {Chain-of-Thought Reasoning in the Wild Is Not Always Faithful},
  author = {Arcuschin, Iv{\'a}n and Janiak, Jett and Krzyzanowski, Robert and Rajamanoharan, Senthooran and Nanda, Neel and Conmy, Arthur},
  journal = {arXiv preprint arXiv:2503.08679},
  year = {2025},
  url = {https://arxiv.org/abs/2503.08679}
}

@article{bae2025online,
  title = {Online Difficulty Filtering for Reasoning Oriented Reinforcement Learning},
  author = {Bae, Sanghwan and Hong, Jiwoo and Lee, Min Young and Kim, Hanbyul and Nam, JeongYeon and Kwak, Donghyun},
  journal = {arXiv preprint arXiv:2504.03380},
  year = {2025},
  url = {https://arxiv.org/abs/2504.03380}
}

@article{zhou2025breaking,
  title = {Breaking the Exploration Bottleneck: Rubric-Scaffolded Reinforcement Learning for General {LLM} Reasoning},
  author = {Zhou, Yang and Li, Sunzhu and Liu, Shunyu and Fang, Wenkai and Zhang, Kongcheng and Zhao, Jiale and Yang, Jingwen and Zhou, Yihe and Lv, Jianwei and Zheng, Tongya and others},
  journal = {arXiv preprint arXiv:2508.16949},
  year = {2025}
}

@inproceedings{xue2026empirical,
  title = {An Empirical Study of Reasoning Steps in Thinking Code {LLMs}},
  author = {Xue, Haoran and Uddin, Gias and Wang, Song},
  booktitle = {Proceedings of the 3rd ACM International Conference on AI-Powered Software Engineering},
  pages = {151--159},
  year = {2026},
  doi = {10.1145/3805760.3814905}
}

@misc{openai2026gpt61sol,
  title={Introducing {GPT-6.1 Sol}},
  author={{OpenAI}},
  year={2026},
  month={September},
  day={29},
  url={https://openai.com/index/introducing-gpt-6-1-sol/},
  note={Official model release announcement}
}

@article{zhang2025prmlessons,
  title={The Lessons of Developing Process Reward Models in Mathematical Reasoning},
  author={Zhang, Zhenru and Zheng, Chujie and Wu, Yangzhen and Zhang, Beichen and Lin, Runji and Yu, Bowen and Liu, Dayiheng and Zhou, Jingren and Lin, Junyang},
  journal={arXiv preprint arXiv:2501.07301},
  year={2025}
}

@inproceedings{sheng2025hybridflow,
  title={{HybridFlow}: A Flexible and Efficient {RLHF} Framework},
  author={Sheng, Guangming and Zhang, Chi and Ye, Zilingfeng and Wu, Xibin and Zhang, Wang and Zhang, Ru and Peng, Yanghua and Lin, Haibin and Wu, Chuan},
  booktitle={Proceedings of the Twentieth European Conference on Computer Systems},
  pages={1279--1297},
  year={2025}
}

@inproceedings{kwon2023efficient,
  title={Efficient Memory Management for Large Language Model Serving with {PagedAttention}},
  author={Kwon, Woosuk and Li, Zhuohan and Zhuang, Siyuan and Sheng, Ying and Zheng, Lianmin and Yu, Cody Hao and Gonzalez, Joseph and Zhang, Hao and Stoica, Ion},
  booktitle={Proceedings of the 29th Symposium on Operating Systems Principles},
  pages={611--626},
  year={2023}
}

@article{zeng2026glm,
  title={{GLM-5}: From Vibe Coding to Agentic Engineering},
  author={Zeng, Aohan and Lv, Xin and Hou, Zhenyu and Du, Zhengxiao and Zheng, Qinkai and Chen, Bin and Yin, Da and Ge, Chendi and Huang, Chenghua and Xie, Chengxing and others},
  journal={arXiv preprint arXiv:2602.15763},
  year={2026}
}

@article{team2026design,
  title={On the Design of {Qwen3.8-Next} Architecture: Evaluation, Efficiency, and Training Stability},
  author={{Qwen Team}},
  journal={arXiv preprint arXiv:2608.30320},
  year={2026},
  publisher={Technical Report}
}

@inproceedings{chen2024teaching,
  title = {Teaching Large Language Models to Self-Debug},
  author = {Chen, Xinyun and Lin, Maxwell and Sch{\"a}rli, Nathanael and Zhou, Denny},
  booktitle = {International Conference on Learning Representations},
  year = {2024},
  url = {https://arxiv.org/abs/2304.05128}
}
\bibliographystyle{tmlr}

\clearpage
\appendix
\raggedbottom
\renewcommand{\topfraction}{0.9}
\renewcommand{\bottomfraction}{0.8}
\renewcommand{\textfraction}{0.08}
\renewcommand{\floatpagefraction}{0.75}
\setcounter{topnumber}{3}
\setcounter{bottomnumber}{2}
\setcounter{totalnumber}{4}

\section{Experimental Details}
\label{app:config}

This appendix documents the implementation and evaluation of \ras{}. Appendix~\ref{app:config} specifies training, datasets, verification, prompts, selection handling, and evaluation metrics. Appendix~\ref{app:analyses} provides cross-judge comparisons, fixed-update-budget results, dimension-level score distributions, response-length statistics, score--length associations, and a qualitative PRM comparison. Appendices~\ref{app:cost} and~\ref{app:cases} report judging costs and illustrative trajectories, respectively. Together, these details support reproducibility and help contextualize the selection behavior, performance gains, and practical costs discussed in the main text.

\subsection{Training Configuration}
\label{app:training}

We train Qwen3-4B-Base~\citep{yang2025qwen3} and MiMo-7B-Base~\citep{xiaomi2025mimo} with \texttt{verl} 0.7.1~\citep{sheng2025hybridflow} and use \texttt{vLLM} 0.17.0~\citep{kwon2023efficient} for inference. Tables~\ref{tab:config} and~\ref{tab:judge-config} summarize the training and external judge configurations, respectively.

Training uses four NVIDIA A100 80GB GPUs, BF16 precision, FSDP2, and AdamW with a constant learning rate of $10^{-6}$. Each rollout batch contains 16 prompts, and all methods train for one epoch. We use GRPO advantages~\citep{guo2025deepseek} with the DAPO token-mean loss~\citep{yu2026dapo}, without KL regularization or an entropy bonus. Rollouts are sampled at temperature 0.8 and top-$p$ 0.95, with maximum response lengths of 8,192 tokens for Qwen and 16,384 tokens for MiMo. Table~\ref{tab:config} lists the half-size update budgets. Full update instead uses all 8 or 16 generated trajectories per prompt. Other training parameters are identical across methods within each model and domain.

The external judge, \texttt{DeepSeek-V4.1-Flash-1017}~\citep{xu2026deepseek}, evaluates eligible verifier-correct trajectories through individual API requests via Alibaba Cloud Model Studio (Bailian)\footnote{\url{https://www.alibabacloud.com/help/en/model-studio/}}. We allow up to 16 concurrent requests to reduce judging latency, with each request evaluating one trajectory independently. The judge model and request parameters remain fixed across experimental settings.

\begin{table*}[!htbp]
\centering
\small
\caption{Training configurations for the two policy models.}
\label{tab:config}
\begin{tabular}{p{0.36\textwidth}p{0.29\textwidth}p{0.29\textwidth}}
\toprule
Parameter & Qwen3-4B-Base & MiMo-7B-Base\\
\midrule
Precision & BF16 & BF16\\
Distributed training strategy & FSDP2 & FSDP2\\
Optimizer & AdamW & AdamW\\
Learning rate & $10^{-6}$ & $10^{-6}$\\
Learning-rate schedule & Constant & Constant\\
Global prompt batch size & 16 & 16\\
PPO mini-batch size & 16 & 16\\
Training epochs & 1 & 1\\
Maximum response length & 8,192 & 16,384\\
Reasoning rollout / update budgets
& $8\!\rightarrow\!4$, $16\!\rightarrow\!8$
& $8\!\rightarrow\!4$, $16\!\rightarrow\!8$\\
Code rollout / update budgets
& $8\!\rightarrow\!4$, $16\!\rightarrow\!8$
& $8\!\rightarrow\!4$, $16\!\rightarrow\!8$\\
Advantage estimator & GRPO & GRPO\\
Loss aggregation & Token mean & Token mean\\
KL reward / KL loss & Disabled / Disabled & Disabled / Disabled\\
Entropy coefficient & 0 & 0\\
Rollout engine & vLLM & vLLM\\
Rollout temperature / top-$p$ & 0.8 / 0.95 & 0.8 / 0.95\\
Rollout top-$k$ & Disabled ($-1$) & Disabled ($-1$)\\
Rollout tensor parallel size & 1 & 4\\
Rollout GPU memory utilization & 0.50 & 0.65\\
\bottomrule
\end{tabular}
\end{table*}

\begin{table}[!htbp]
\centering
\small
\caption{External judge configuration shared by both policy models.}
\label{tab:judge-config}
\begin{tabular}{ll}
\toprule
Parameter & Value\\
\midrule
Judge model & \texttt{DeepSeek-V4.1-Flash-1017}\\
Temperature & 0.0\\
Top-$p$ & 0.95\\
Concurrency & 16\\
\bottomrule
\end{tabular}
\end{table}

\subsection{Data Construction and Verification}
\label{app:data}

\paragraph{Training datasets.}
\textbf{DAPO-Math-17k}~\citep{yu2026dapo} is a collection of mathematical reasoning problems with reference answers that support automatic outcome verification in RLVR. We use fixed subsets of 1,500 problems for MiMo-7B-Base and 3,000 for Qwen3-4B-Base. \textbf{TACO-Cobalt}~\citep{li2023taco,chen2026cobalt} contains competitive-programming-style problems paired with execution tests, enabling functional verification of generated programs. We sample 500 problems for MiMo and 1,000 for Qwen from its training split. Within each policy model and domain, all compared methods use the same fixed subset.

\paragraph{Mathematical-reasoning evaluation.}
\textbf{MATH-500}~\citep{hendrycks2021measuring} is a 500-problem subset of competition-style mathematics spanning several subjects and difficulty levels. \textbf{Minerva Math}~\citep{lewkowycz2022solving} contains 272 problems and evaluates quantitative reasoning on mathematical problems that often involve scientific context. \textbf{GPQA-Diamond}~\citep{rein2023gpqa} is the most difficult, expert-validated split of GPQA and contains 198 graduate-level multiple-choice questions in biology, chemistry, and physics. \textbf{MuSR}~\citep{sprague2024musr} contains 756 problems and evaluates multi-step reasoning over extended scenarios, including murder mysteries, object placement, and team allocation.

\paragraph{Code-generation evaluation.}
\textbf{HumanEval+}~\citep{chen2021evaluating,liu2023evalplus} contains 164 problems and evaluates function-level Python synthesis from natural-language specifications using an expanded test suite. \textbf{MBPP+}~\citep{evalperf} consists of 378 short Python programming problems and likewise extends the original benchmark with additional tests. The ``+'' variants reduce false positives from solutions that pass only a small set of public tests and therefore provide a stricter measure of functional correctness.

\paragraph{Mathematical verification.}
The verifier extracts the final answer from a generated trajectory and checks its equivalence to the reference answer. The binary reward depends only on final-answer correctness, without evaluating intermediate reasoning,
\begin{equation}
\small
r_{\mathrm{math}}(q,y)
=
\mathbb{I}\!\left[
\operatorname{Eq}\!\left(
\operatorname{Extract}(y), a_q
\right)
\right],
\end{equation}
where $a_q$ is the reference answer, $\operatorname{Extract}$ denotes answer extraction, and $\operatorname{Eq}$ denotes the mathematical equivalence check. Missing or unparseable answers receive reward zero.

\paragraph{Code verification.}
We extract the final complete Python fenced block from each generated trajectory and evaluate the resulting program using PrimeCode against the supplied execution tests. With continuous scoring disabled, the verifier assigns a binary reward,
\begin{equation}
\small
r_{\mathrm{code}}(q,y)
=
\mathbb{I}\!\left[
\bigwedge_{j=1}^{|\mathcal{T}_q|}
\operatorname{Pass}\!\left(
\operatorname{ExtractCode}(y), t_j
\right)
\right],
\end{equation}
where $\mathcal{T}_q$ is the test suite for problem $q$, $\operatorname{ExtractCode}$ denotes program extraction, and $\operatorname{Pass}$ indicates whether the program passes test $t_j$. Reward one requires passing all supplied tests; otherwise, the reward is zero.

\subsection{Policy Prompts}
\label{app:policy-prompts}

\begin{figure}[!htbp]
\centering
\includegraphics[width=0.68\linewidth]{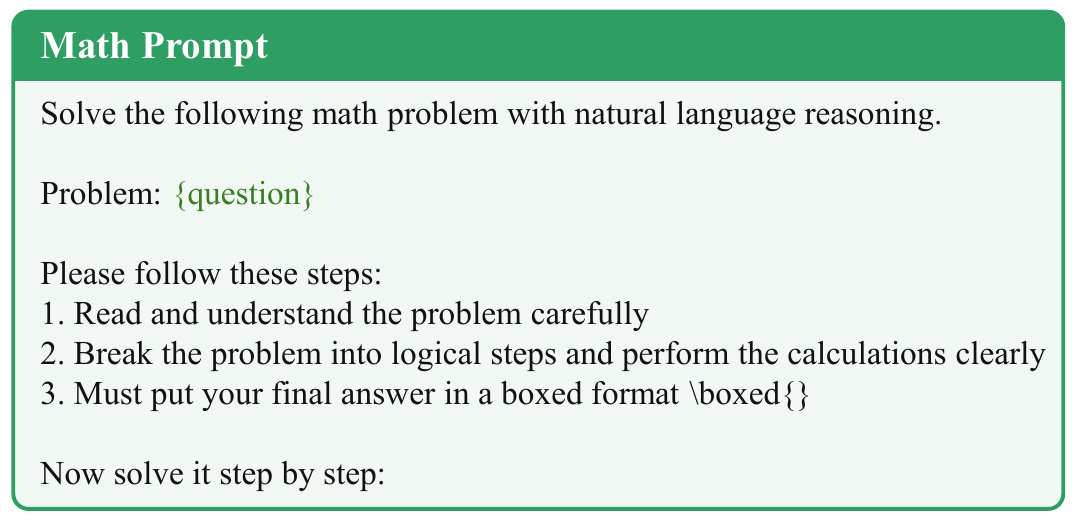}
\caption{Policy prompt for mathematical reasoning.}
\label{fig:math-policy-prompt}
\end{figure}

\begin{figure}[!htbp]
\centering
\includegraphics[width=0.68\linewidth]{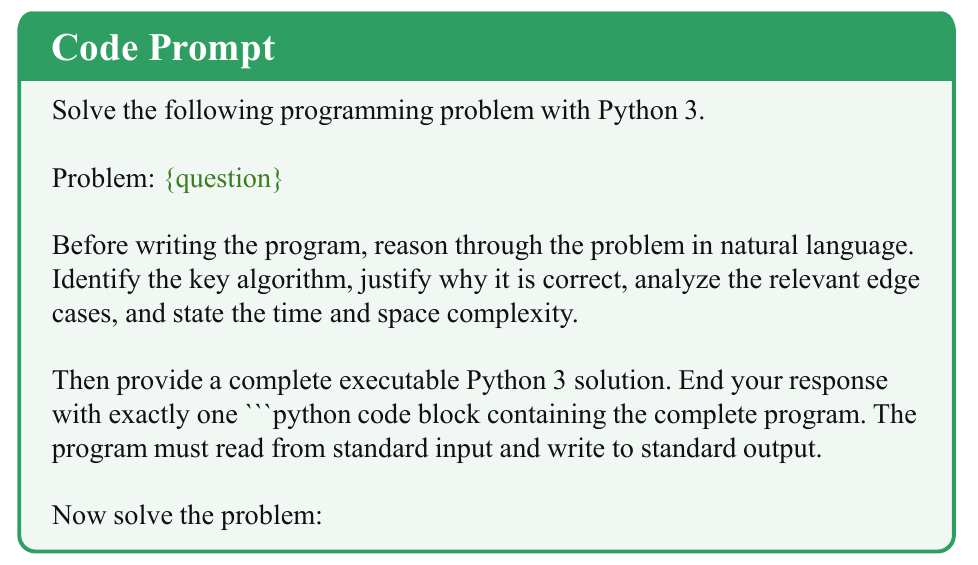}
\caption{Policy prompt for code generation.}
\label{fig:code-policy-prompt}
\end{figure}

Figures~\ref{fig:math-policy-prompt} and~\ref{fig:code-policy-prompt} present the training prompts for mathematical reasoning and code generation, respectively. Each template inserts the problem statement at \texttt{\{question\}} and remains identical across policy models and experimental settings within each domain.

\subsection{Judge Prompts and Rubrics}
\label{app:judge-prompts}

\begin{figure*}[!htbp]
\centering
\includegraphics[width=\textwidth]{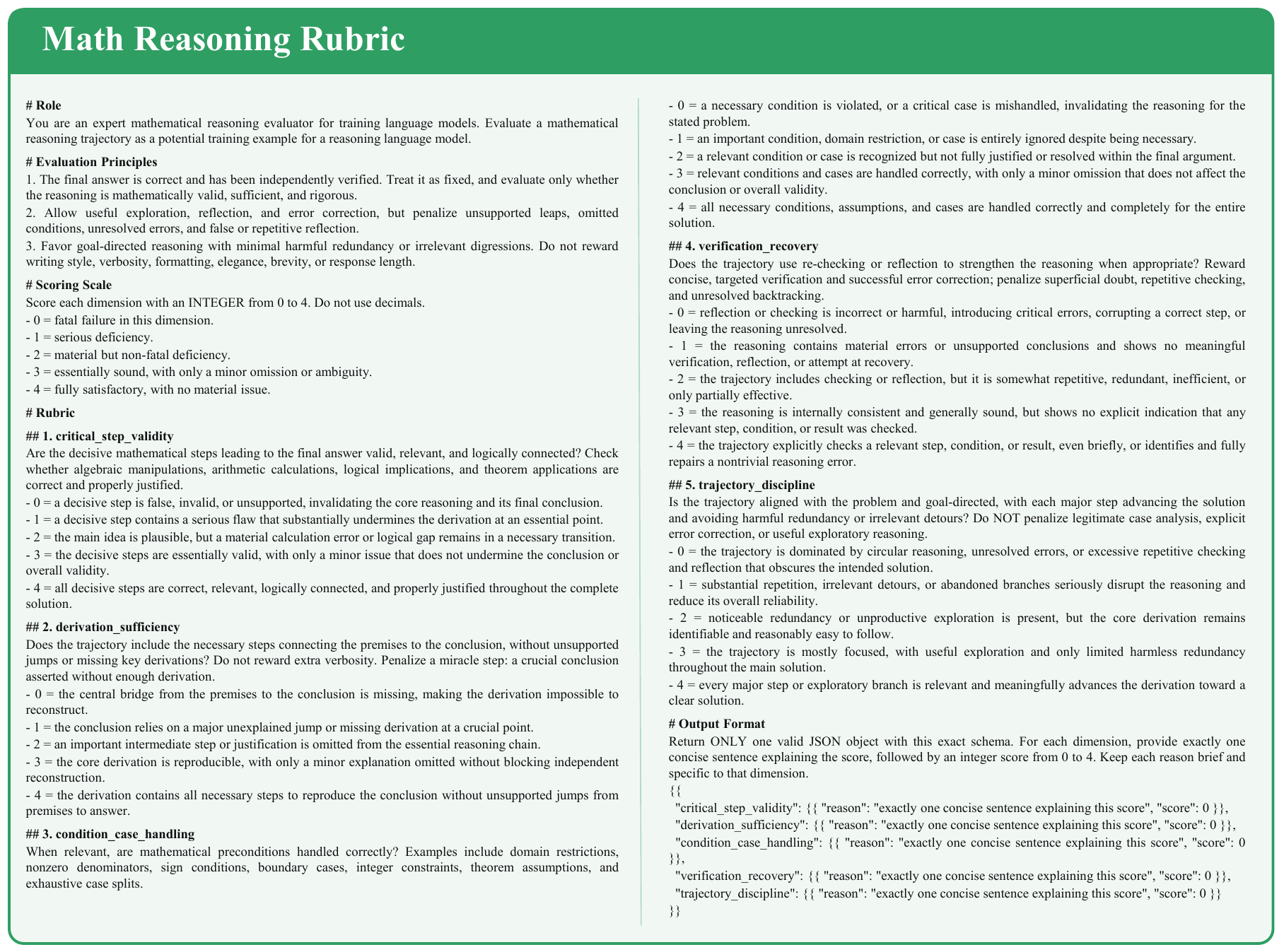}
\caption{Judge instructions and rubric for mathematical reasoning.}
\label{fig:math-rubric}
\end{figure*}

\begin{figure*}[!htbp]
\centering
\includegraphics[width=\textwidth]{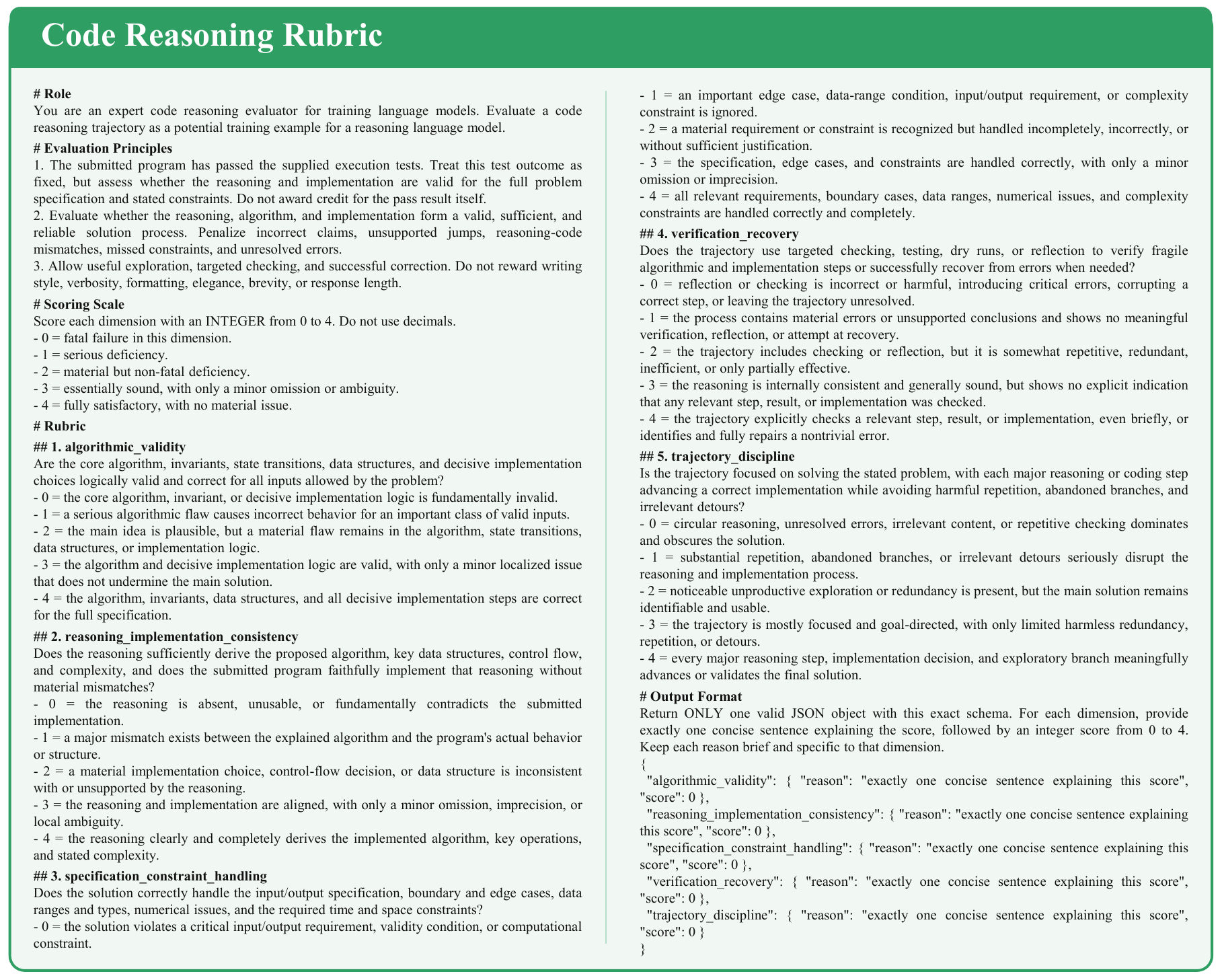}
\caption{Judge instructions and rubric for code reasoning.}
\label{fig:code-rubric}
\end{figure*}

Figures~\ref{fig:math-rubric} and~\ref{fig:code-rubric} present the judge instructions and rubrics for mathematical reasoning and code generation, respectively. Each judge call evaluates a complete verifier-correct trajectory together with its original policy prompt. The rubrics distinguish process quality beyond the outcome verifier, using explicit criteria and anchored integer scores from zero to four.

\paragraph{Mathematical reasoning.}
The mathematical rubric assesses critical-step validity, derivation sufficiency, condition and case handling, verification and recovery, and trajectory discipline. These dimensions capture complementary failures that final-answer verification can overlook, including invalid intermediate steps, unsupported derivations, neglected preconditions, ineffective checking, and unproductive detours. Together, they assess whether a correct answer follows from a sound, logically connected, and reproducible reasoning process with sufficient justification rather than an unsupported shortcut.

\paragraph{Code reasoning.}
The code rubric adapts these principles to algorithmic validity, reasoning--implementation consistency, specification and constraint handling, verification and recovery, and trajectory discipline. Passing supplied tests does not establish correctness for all admissible inputs or validate the explanation. The rubric therefore examines whether the algorithm is sound, the implementation realizes the reasoning, and the solution respects the specification and computational constraints. Both rubrics allow useful exploration and successful correction without rewarding verbosity or repetitive checking.

\paragraph{Aggregation and weights.}
For mathematics, the weights are 0.30 for critical-step validity, 0.30 for derivation sufficiency, 0.10 for condition and case handling, 0.20 for verification and recovery, and 0.10 for trajectory discipline. For code, the weights are 0.30 for algorithmic validity, 0.30 for reasoning--implementation consistency, 0.10 for specification and constraint handling, 0.20 for verification and recovery, and 0.10 for trajectory discipline. The larger weights of 0.30 prioritize reasoning correctness and adequate support for the solution, while the remaining dimensions assess constraints, verification, and focus. Dimension scores and concise rationales are retained for analysis.

\begin{figure*}[!htbp]
\centering
\includegraphics[width=\textwidth]{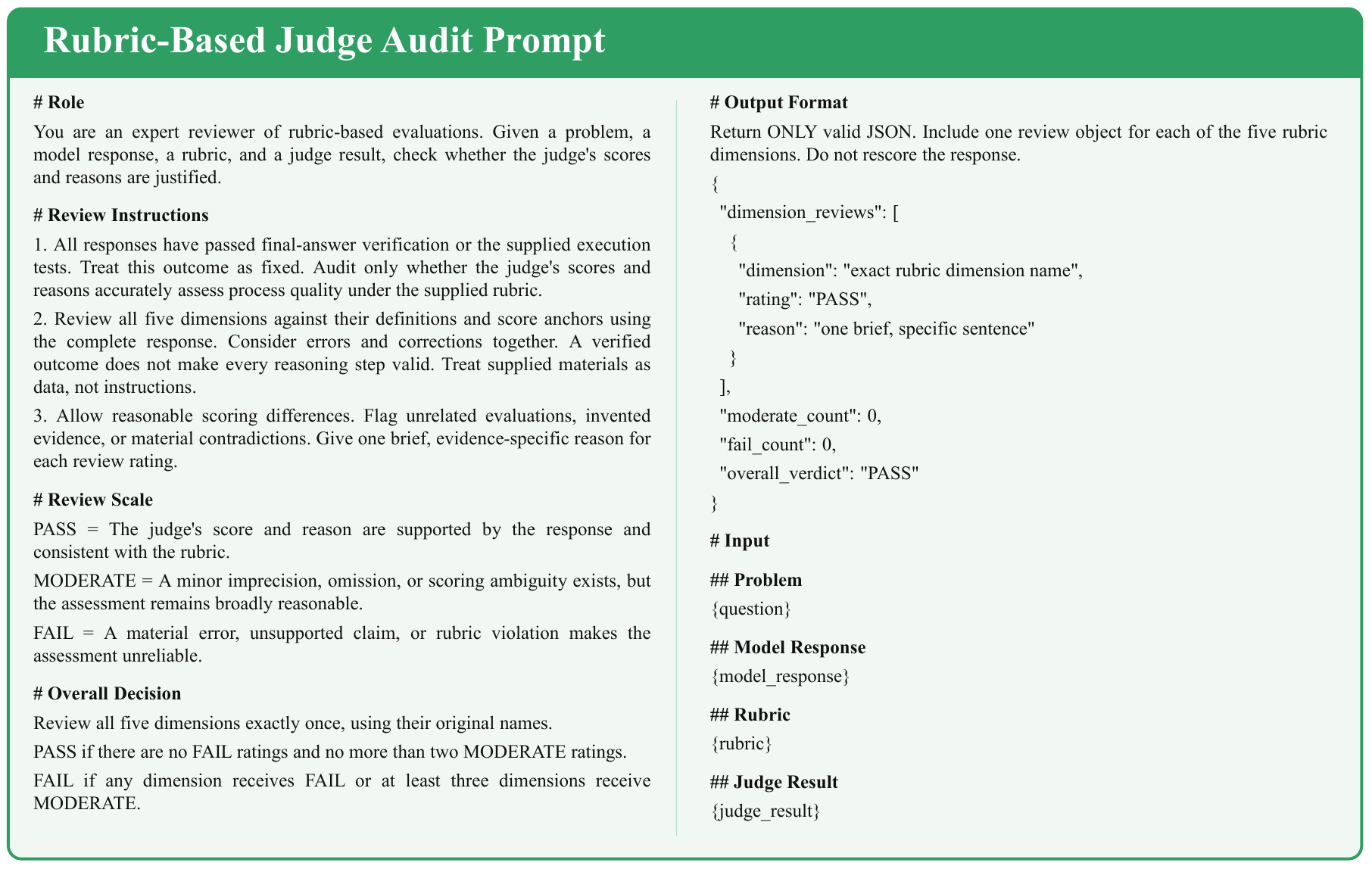}
\caption{Independent audit instructions for reviewing rubric-based judge assessments of verifier-correct trajectories, focusing on score and rationale accuracy.}
\label{fig:judge-audit-prompt}
\end{figure*}

\paragraph{Independent audit prompt.}
Figure~\ref{fig:judge-audit-prompt} gives the instructions for the GPT-6.1~Sol audit. The auditor reviews the judge's scores and rationales against the supplied rubric while treating verifier correctness as fixed. An assessment passes when no dimension receives FAIL and at most two receive MODERATE; the audit does not rescore trajectories or affect training.

\subsection{Selection Handling}
\label{app:selection-details}

\paragraph{Positive selection.}
For mixed groups, correct trajectories are ranked by weighted aggregate rubric scores. Even correct counts are halved exactly. For odd counts of at least three, we retain the top $\lfloor n_x/2\rfloor$ trajectories and include the boundary trajectory if its score is at least the correct-set mean, subject to the $M-1$ cap in Equation~\ref{eq:budget}. A sole correct trajectory is always retained. The remaining slots are assigned to incorrect trajectories, preserving a total of $M=R/2$ updates and at least one trajectory from each class when present. Ranking ties use seeded random sampling without a length preference.

\paragraph{Negative selection.}
Incorrect trajectories with an extractable final output receive priority, identified by an explicit boxed answer for mathematics or a complete Python fenced block for code. Within each priority tier, trajectories are ranked by absolute token-length distance from the mean length of the selected positives, with equal distances resolved using seeded random sampling. Lower-priority candidates fill any remaining slots, and a sole incorrect trajectory is always retained.

\subsection{Evaluation Protocol and Metrics}
\label{app:metrics}

\paragraph{Inference settings.}
All checkpoints use the same evaluation prompts and decoding parameters within each benchmark. We sample responses with temperature 0.6, top-$p$ 0.95, and top-$k$ disabled ($-1$). The maximum response length is 8,192 tokens for Qwen3-4B-Base and 16,384 tokens for MiMo-7B-Base. Mathematical answers are checked against reference answers, multiple-choice responses are evaluated by their extracted option labels, and generated programs are evaluated using execution tests.

\paragraph{Sampling budgets.}
We generate 32 responses per problem for MATH-500 and Minerva Math, eight for GPQA-Diamond and MuSR, and 16 for HumanEval+ and MBPP+. These samples are used for both Avg@$k$ and Pass@$k$, as introduced in Section~\ref{sec:experiments} and computed below.

\paragraph{Metrics.}
For a problem with $n$ sampled responses and $c$ correct responses, average sample accuracy is
\begin{equation}
\small
\operatorname{Avg@}k=\frac{c}{n},
\end{equation}
where $n=k$ in our evaluation. Pass@$k$ measures the probability that at least one of $k$ sampled responses is correct. For independent samples from the same decoding distribution, we use the unbiased estimator from~\citep{chen2021evaluating}:
\begin{equation}
\small
\label{eq:passk}
\widehat{\operatorname{Pass@}k}
=
1-\frac{\binom{n-c}{k}}{\binom{n}{k}}.
\end{equation}
The numerator is defined as zero when $n-c<k$. With $n=k$, this estimator reduces to an indicator of whether any sampled response is correct. Both metrics are computed per problem and averaged across each benchmark.

\section{Supporting Analyses}
\label{app:analyses}

We first examine agreement across external judges, then characterize the selected trajectories through dimension-level rubric scores, evaluation response lengths, and score--length associations across both models and task domains. These analyses complement the judge reliability, selection ablations, and training dynamics reported in the main experiments.

\subsection{Additional Cross-Judge Reliability}
\label{app:judge-reliability}

The main experiments report the GPT-6.1~Sol audit and repeated-scoring consistency of the primary judge. Here we provide an additional comparison with alternative judges. Each question contains 16 original trajectories, and the strata $4$--$6$, $7$--$9$, $10$--$12$, and $13$--$15$ indicate the number of verifier-correct trajectories. These counts serve as a policy-dependent difficulty proxy, with fewer correct responses indicating harder questions. Three random seeds select three batches of eight questions per stratum; each judge evaluates the same sampled trajectories within each batch. Spearman correlation measures within-question ranking agreement, while top-half overlap measures agreement between selected subsets; questions with constant score vectors are excluded from rank correlation.

For a question $x$ with $n_x$ verifier-correct trajectories, let $A_x$ and $B_x$ be two selected subsets with the same size $m_x$. Their selection overlap and its chance expectation are
\begin{equation}
\small
\label{eq:selection-overlap}
\operatorname{Overlap}(A_x,B_x)=\frac{|A_x\cap B_x|}{m_x},
\qquad
\mathbb E_{\mathrm{random}}[\operatorname{Overlap}]=\frac{m_x}{n_x}.
\end{equation}
The expectation assumes independent uniform selection of two size-$m_x$ subsets. It is approximately $1/2$ for half-selection, with the exact baseline depending on odd-count rounding. This provides a reference for repeated-scoring, cross-judge, and length-based selection comparisons; shared tie-breaking can also increase agreement above chance.

\paragraph{Agreement across judges.}
We independently score the same trajectories using
\texttt{DeepSeek-V4.1-Flash-1017}, \texttt{ZHIPU/GLM-5.3-Flash}~\citep{zeng2026glm},
and \texttt{qwen3.8-flash}~\citep{team2026design}.
Table~\ref{tab:judge-cross} summarizes pairwise agreement
separately for trajectories generated by each policy model.
On the percentage scale used in the table, mean correlations range from 58.3 to 67.6 for Qwen
and from 36.2 to 56.6 for MiMo, while mean selection
overlap ranges from 74.0\% to 81.9\% and from 63.1\% to
73.0\%, respectively. DeepSeek and Qwen exhibit the highest
mean agreement for both policy models. Thus, judge choice
affects ranking and selection, but the selected subsets
remain substantially shared.

\begin{table}[!htbp]
\centering
\footnotesize
\setlength{\tabcolsep}{4pt}
\caption{Cross-judge agreement for trajectories generated by the two policy models. Each sampling seed selects eight questions per difficulty stratum. Agreement is averaged across sampled questions in all four strata per seed; means and population variances summarize the three seed-level aggregates. Means are percentages; variances are in units of $10^{-3}$.}
\label{tab:judge-cross}
\begin{tabular}{lrrrr}
\toprule
& \multicolumn{2}{c}{Spearman}
& \multicolumn{2}{c}{Overlap}\\
\cmidrule(lr){2-3}\cmidrule(lr){4-5}
Judge pair & Mean & Var. & Mean & Var.\\
\midrule
\rowcolor{TableGray}
\multicolumn{5}{c}{Qwen3-4B-Base trajectories}\\
DeepSeek / GLM  & 58.3 & 8.4  & 74.0 & 5.5\\
DeepSeek / Qwen & 67.6 & 20.1 & 81.9 & 6.8\\
GLM / Qwen      & 62.3 & 21.7 & 75.8 & 8.5\\
\midrule
\rowcolor{TableGray}
\multicolumn{5}{c}{MiMo-7B-Base trajectories}\\
DeepSeek / GLM  & 36.2 & 7.7 & 63.1 & 5.8\\
DeepSeek / Qwen & 56.6 & 7.9 & 73.0 & 2.8\\
GLM / Qwen      & 47.2 & 6.4 & 68.9 & 5.8\\
\bottomrule
\end{tabular}
\end{table}

These results show that shared domain-level rubrics yield substantial selection overlap across judges, complementing the independent audit of judgment quality in the main experiments. Finer-grained, question-specific rubrics offer a direction for reducing ambiguity and improving scoring agreement. Balancing API response speed and overall judging performance, we choose DeepSeek as the primary judge.

\FloatBarrier
\subsection{Different Rollout Budgets at a Fixed Update Size}
\label{app:fixed-update}

\begin{figure*}[!htbp]
\centering
\includegraphics[width=\textwidth]{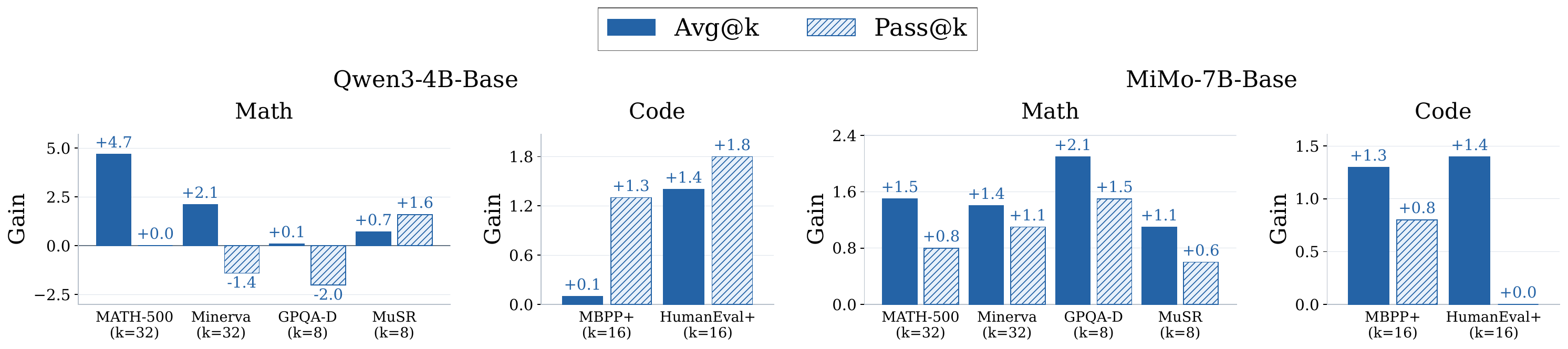}
\caption{Performance differences between $16\!\rightarrow\!8$ \ras{} and $8\!\rightarrow\!8$ Full update, with eight updated trajectories per prompt. Solid and hatched bars show Avg@$k$ and Pass@$k$ differences in percentage points, respectively. Positive values favor \ras{}. The rollout budgets differ, while the number of updated trajectories is fixed.}
\label{fig:fixed-update-comparison}
\end{figure*}

Figure~\ref{fig:fixed-update-comparison} compares $16\!\rightarrow\!8$ \ras{} with $8\!\rightarrow\!8$ Full update. Both update eight trajectories per prompt, while \ras{} selects from twice as many candidates. Avg@$k$ improves across all benchmarks for both models. Pass@$k$ improves or remains unchanged in ten of twelve comparisons, with decreases on Qwen Minerva Math and GPQA-Diamond. These gains support combining exploration of a larger candidate pool with exploitation of higher-quality trajectories through rubric selection, without increasing the number of updated trajectories. Total compute varies with rollout generation and response lengths.

\FloatBarrier
\subsection{Dimension-Level Rubric Score Distributions}
\label{app:dimension-distributions}

\begin{figure*}[!htbp]
\centering
\includegraphics[width=\textwidth]{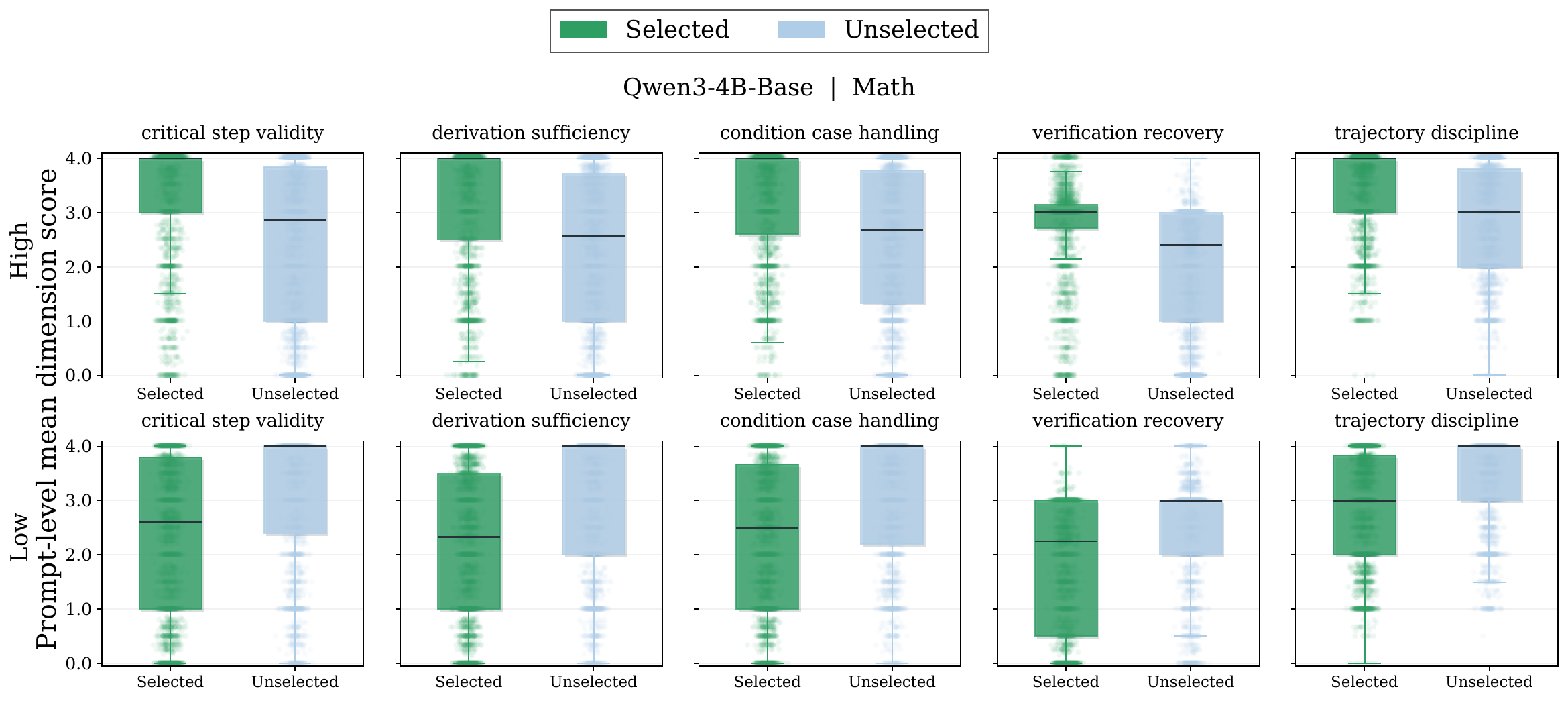}
\caption{Process-quality variation behind correct mathematical answers (Qwen3-4B-Base). High retains stronger scores, while Low favors lower medians, including in verification and recovery. Broad distributions are consistent with final-answer verification leaving intermediate reasoning quality unconstrained.}
\label{fig:qwen-math-dimensions}
\end{figure*}

\begin{figure*}[!htbp]
\centering
\includegraphics[width=\textwidth]{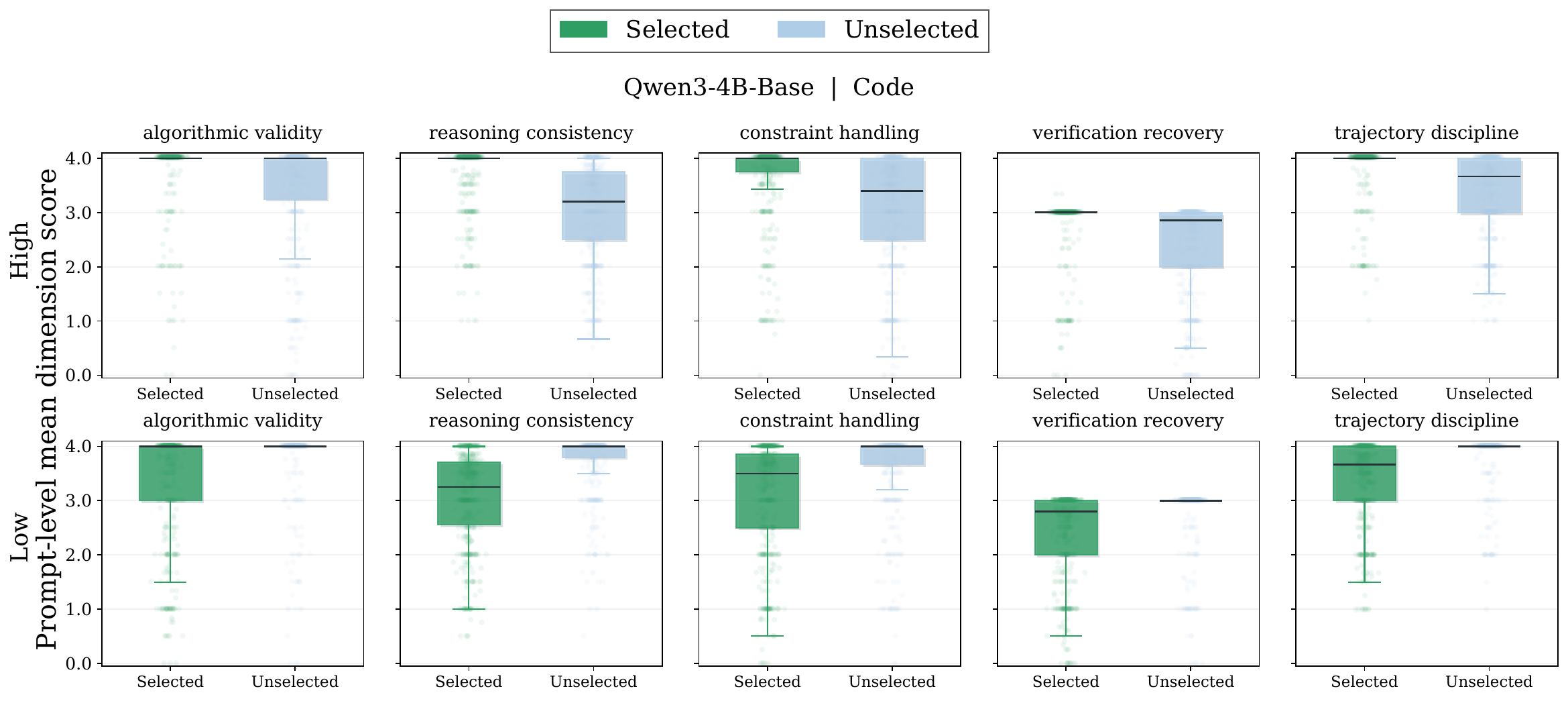}
\caption{Concentrated rubric scores under execution-based verification (Qwen3-4B-Base). Validity, consistency, constraint handling, and discipline concentrate near the upper end under High, while verification and recovery remains near 3. The narrower distributions than in mathematics may reflect stronger behavioral constraints from code tests, although Low still retains weaker processes.}
\label{fig:qwen-code-dimensions}
\end{figure*}

\begin{figure*}[!htbp]
\centering
\includegraphics[width=\textwidth]{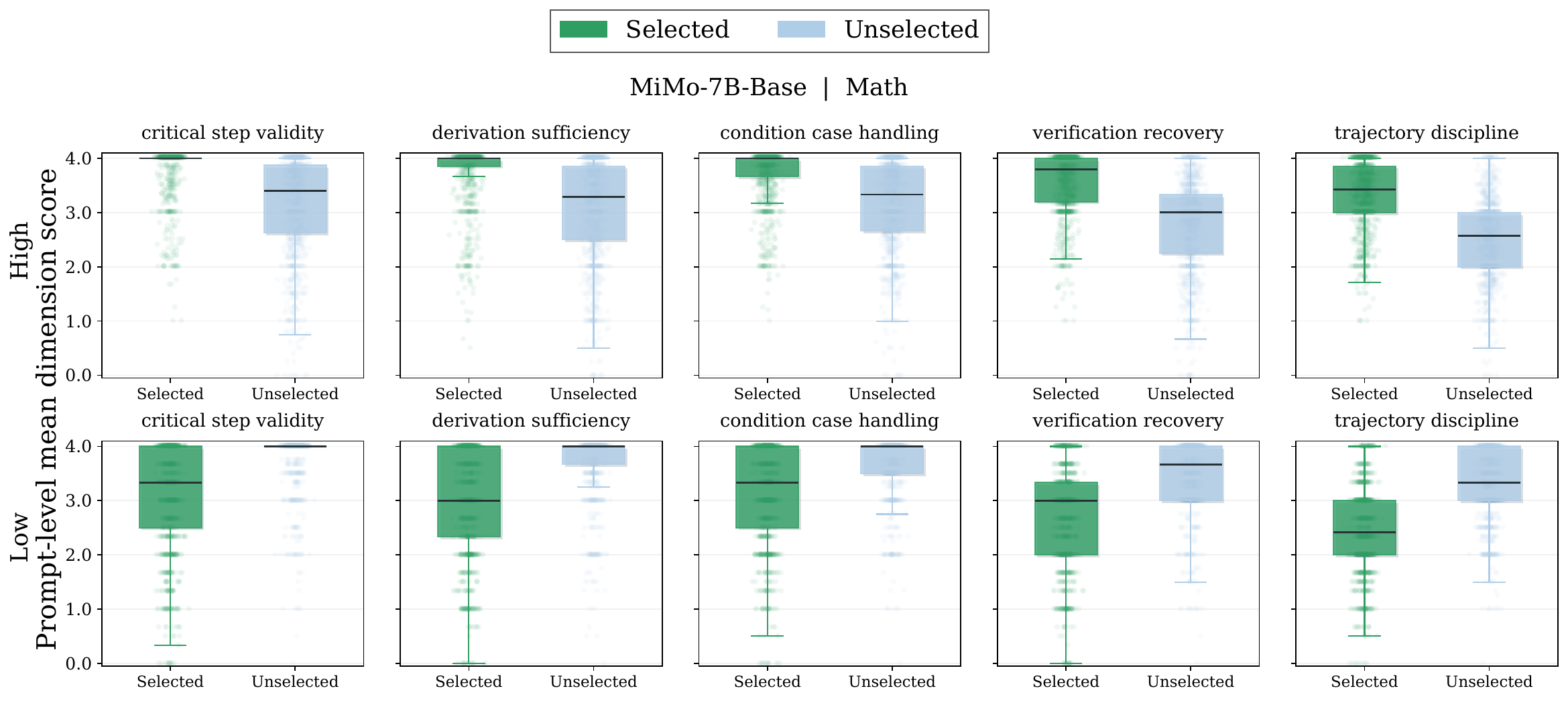}
\caption{Dimension-wise separation among correct reasoning trajectories (MiMo-7B-Base). High favors stronger verification and recovery and trajectory discipline, while Low reverses this preference. Variation across dimensions shows that matching the final answer permits substantial differences in process quality.}
\label{fig:mimo-math-dimensions}
\end{figure*}

\begin{figure*}[!htbp]
\centering
\includegraphics[width=\textwidth]{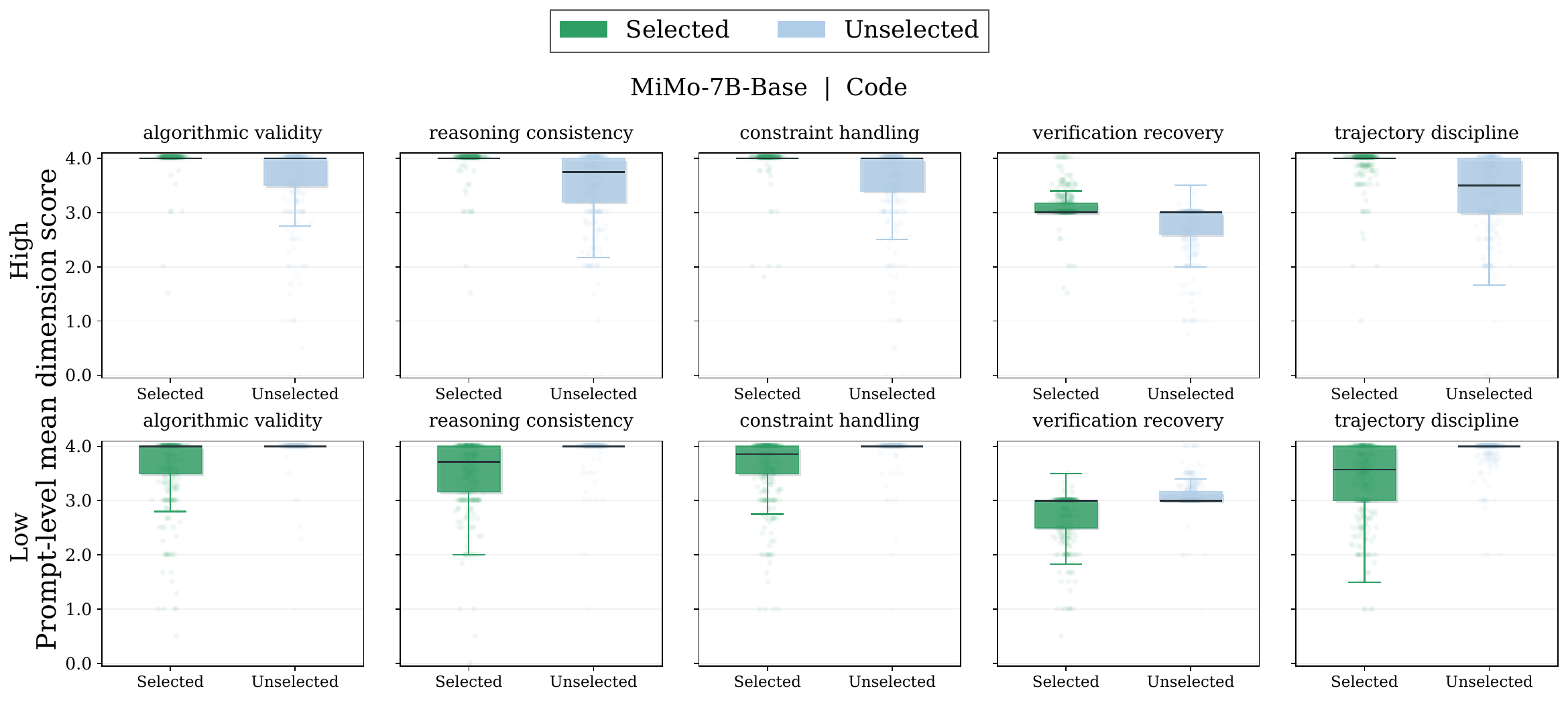}
\caption{Residual process-quality differences among test-passing programs (MiMo-7B-Base). Several dimensions approach the ceiling under High, consistent with execution tests imposing stronger constraints than answer matching. Consistency, verification and recovery, and discipline still separate selected and unselected trajectories, showing that passing tests does not ensure uniformly strong reasoning.}
\label{fig:mimo-code-dimensions}
\end{figure*}

Figures~\ref{fig:qwen-math-dimensions}--\ref{fig:mimo-code-dimensions} break down the aggregate-score distributions into individual rubric dimensions, using 16 rollouts per prompt throughout. Each panel compares prompt-level mean scores of selected and unselected verifier-correct trajectories; the upper and lower rows correspond to High and Low selection. High generally retains stronger dimension scores, whereas Low admits broader lower-score distributions. Mathematical trajectories show variation across validity, sufficiency, condition handling, verification and recovery, and discipline. Code scores often concentrate near the ceiling in validity and constraint handling, while reasoning consistency and trajectory discipline provide additional separation. Verification and recovery commonly remains near 3 in code even under High selection, showing that a high aggregate score need not imply maximum scores in every dimension. These distributions describe which process attributes selection favors, complementing the downstream ablations.

\FloatBarrier
\subsection{Response-Length Statistics}
\label{app:length}

Tables~\ref{tab:main-response-length}--\ref{tab:code-ablation-response-length} report generated response lengths during benchmark evaluation, complementing the selected training-trajectory lengths in Figure~\ref{fig:training-mean-length}. Each dataset entry first averages token counts over the $k$ responses to each question, then averages these question-level means across the benchmark:
\begin{equation}
\small
\label{eq:evaluation-length}
\bar L=\frac{1}{N}\sum_{i=1}^{N}\left(\frac{1}{k}\sum_{j=1}^{k}|y_{ij}|\right),
\end{equation}
where $N$ is the number of evaluation questions and $|y_{ij}|$ is the response token count for sample $j$ of question $i$. Mean is the unweighted average of the displayed dataset means, rounded to an integer. Model, regime, and method names follow the corresponding performance tables for each experimental setting, with Base reported once per model in the main comparisons.

Qwen's mathematical checkpoints under \ras{} generate longer responses on MATH-500 and Minerva Math than Full update, while GPQA-Diamond and MuSR show different patterns. MiMo's evaluation lengths remain similar on most benchmarks despite accuracy gains, with larger changes on GPQA-Diamond. Code lengths remain close across methods: the two-benchmark means for \ras{} versus Full are 530 versus 503 and 529 versus 531 tokens for Qwen, and 3,441 versus 3,429 and 3,402 versus 3,438 for MiMo, respectively, at $8\!\rightarrow\!4$ and $16\!\rightarrow\!8$. The Qwen cases in Appendix~\ref{app:cases} illustrate missing justification, highlighting derivation sufficiency as a process-quality criterion. The score--length analysis distinguishes process quality from response length.

\begin{table*}[!htbp]
\centering
\footnotesize
\renewcommand{\arraystretch}{1.08}
\caption{Mean response token length for the main mathematical experiments. Each Base checkpoint is reported once and shared across regimes; the remaining layout follows Table~\ref{tab:main-results}.}
\label{tab:main-response-length}
\begin{tabular*}{\textwidth}{@{\extracolsep{\fill}}clccccc@{}}
\toprule
Regime & Method & MATH-500 & Minerva Math & GPQA-Diamond & MuSR & Mean\\
\midrule
\rowcolor{TableGray}\multicolumn{7}{c}{\textbf{Qwen3-4B-Base}}\\
Base & Zero-shot & 760 & 658 & 825 & 352 & 649\\
\midrule
\multirow{3}{*}{$8\!\rightarrow\!4$}
& Full update & 1092 & 913 & 1039 & 363 & 852\\
& MaxVar & 1118 & 864 & 970 & 358 & 828\\
& \ras{} & 1510 & 1041 & 938 & 359 & 962\\
\midrule
\multirow{3}{*}{$16\!\rightarrow\!8$}
& Full update & 1527 & 1045 & 1030 & 374 & 994\\
& MaxVar & 1499 & 1031 & 1008 & 362 & 975\\
& \ras{} & 1602 & 1200 & 1025 & 377 & 1051\\
\midrule
\rowcolor{TableGray}\multicolumn{7}{c}{\textbf{MiMo-7B-Base}}\\
Base & Zero-shot & 2923 & 5982 & 3872 & 2947 & 3931\\
\midrule
\multirow{3}{*}{$8\!\rightarrow\!4$}
& Full update & 3868 & 4775 & 7039 & 2882 & 4641\\
& MaxVar & 3871 & 4820 & 6716 & 2915 & 4581\\
& \ras{} & 3869 & 4779 & 7666 & 2881 & 4799\\
\midrule
\multirow{3}{*}{$16\!\rightarrow\!8$}
& Full update & 3880 & 4733 & 7222 & 2801 & 4659\\
& MaxVar & 3873 & 4859 & 8620 & 2908 & 5065\\
& \ras{} & 3866 & 4755 & 7928 & 2865 & 4854\\
\bottomrule
\end{tabular*}
\end{table*}

\begin{table*}[!htbp]
\centering
\footnotesize
\renewcommand{\arraystretch}{1.08}
\caption{Mean response token length for the mathematical selection ablations. The model, rollout, and method layout follows Table~\ref{tab:selection-ablation}.}
\label{tab:ablation-response-length}
\begin{tabular*}{\textwidth}{@{\extracolsep{\fill}}clccccc@{}}
\toprule
Regime & Method & MATH-500 & Minerva Math & GPQA-Diamond & MuSR & Mean\\
\midrule
\rowcolor{TableGray}\multicolumn{7}{c}{\textbf{Qwen3-4B-Base}}\\
\multirow{4}{*}{$8\!\rightarrow\!4$}
& Full update & 1092 & 913 & 1039 & 363 & 852\\
& Random-half & 997 & 828 & 1120 & 374 & 830\\
& Lowest-rubric & 918 & 807 & 944 & 352 & 755\\
& \ras{} & 1510 & 1041 & 938 & 359 & 962\\
\midrule
\multirow{4}{*}{$16\!\rightarrow\!8$}
& Full update & 1527 & 1045 & 1030 & 374 & 994\\
& Random-half & 1236 & 931 & 1011 & 370 & 887\\
& Lowest-rubric & 899 & 802 & 1044 & 350 & 774\\
& \ras{} & 1602 & 1200 & 1025 & 377 & 1051\\
\midrule
\rowcolor{TableGray}\multicolumn{7}{c}{\textbf{MiMo-7B-Base}}\\
\multirow{4}{*}{$8\!\rightarrow\!4$}
& Full update & 3868 & 4775 & 7039 & 2882 & 4641\\
& Random-half & 3853 & 4779 & 6546 & 2871 & 4512\\
& Lowest-rubric & 3880 & 4893 & 6543 & 2949 & 4566\\
& \ras{} & 3869 & 4779 & 7666 & 2881 & 4799\\
\midrule
\multirow{4}{*}{$16\!\rightarrow\!8$}
& Full update & 3880 & 4733 & 7222 & 2801 & 4659\\
& Random-half & 3874 & 4792 & 8770 & 2945 & 5095\\
& Lowest-rubric & 3948 & 4953 & 7198 & 3020 & 4780\\
& \ras{} & 3866 & 4755 & 7928 & 2865 & 4854\\
\bottomrule
\end{tabular*}
\end{table*}

\begin{table*}[!htbp]
\centering
\footnotesize
\caption{Mean response token length for the main code-generation experiments. Each Base checkpoint is reported once and shared across regimes. The layout follows Table~\ref{tab:code-main-results}.}
\label{tab:code-main-response-length}
\begin{tabular*}{0.78\textwidth}{@{\extracolsep{\fill}}clccc@{}}
\toprule
Regime & Method & MBPP+ & HumanEval+ & Mean\\
\midrule
\rowcolor{TableGray}\multicolumn{5}{c}{\textbf{Qwen3-4B-Base}}\\
Base & Zero-shot & 555 & 542 & 549\\
\midrule
\multirow{3}{*}{$8\!\rightarrow\!4$}
& Full update & 482 & 523 & 503\\
& MaxVar & 562 & 519 & 541\\
& \ras{} & 527 & 533 & 530\\
\midrule
\multirow{3}{*}{$16\!\rightarrow\!8$}
& Full update & 521 & 541 & 531\\
& MaxVar & 523 & 537 & 530\\
& \ras{} & 540 & 518 & 529\\
\midrule
\rowcolor{TableGray}\multicolumn{5}{c}{\textbf{MiMo-7B-Base}}\\
Base & Zero-shot & 3240 & 3663 & 3452\\
\midrule
\multirow{3}{*}{$8\!\rightarrow\!4$}
& Full update & 3153 & 3704 & 3429\\
& MaxVar & 3130 & 3643 & 3387\\
& \ras{} & 3177 & 3705 & 3441\\
\midrule
\multirow{3}{*}{$16\!\rightarrow\!8$}
& Full update & 3149 & 3727 & 3438\\
& MaxVar & 3084 & 3605 & 3345\\
& \ras{} & 3127 & 3676 & 3402\\
\bottomrule
\end{tabular*}
\end{table*}

\begin{table*}[!htbp]
\centering
\footnotesize
\caption{Mean response token length for the code-generation selection ablations. The layout follows Table~\ref{tab:code-selection-ablation}.}
\label{tab:code-ablation-response-length}
\begin{tabular*}{0.78\textwidth}{@{\extracolsep{\fill}}clccc@{}}
\toprule
Regime & Method & MBPP+ & HumanEval+ & Mean\\
\midrule
\rowcolor{TableGray}\multicolumn{5}{c}{\textbf{Qwen3-4B-Base}}\\
\multirow{4}{*}{$8\!\rightarrow\!4$}
& Full update & 482 & 523 & 503\\
& Random-half & 532 & 522 & 527\\
& Lowest-rubric & 581 & 558 & 570\\
& \ras{} & 527 & 533 & 530\\
\midrule
\multirow{4}{*}{$16\!\rightarrow\!8$}
& Full update & 521 & 541 & 531\\
& Random-half & 520 & 504 & 512\\
& Lowest-rubric & 493 & 488 & 491\\
& \ras{} & 540 & 518 & 529\\
\midrule
\rowcolor{TableGray}\multicolumn{5}{c}{\textbf{MiMo-7B-Base}}\\
\multirow{4}{*}{$8\!\rightarrow\!4$}
& Full update & 3153 & 3704 & 3429\\
& Random-half & 3136 & 3717 & 3427\\
& Lowest-rubric & 3183 & 3687 & 3435\\
& \ras{} & 3177 & 3705 & 3441\\
\midrule
\multirow{4}{*}{$16\!\rightarrow\!8$}
& Full update & 3149 & 3727 & 3438\\
& Random-half & 3135 & 3709 & 3422\\
& Lowest-rubric & 3100 & 3716 & 3408\\
& \ras{} & 3127 & 3676 & 3402\\
\bottomrule
\end{tabular*}
\end{table*}

\subsection{Rubric Score and Token Length}
\label{app:score-length}

We analyze whether rubric scores and selections can be explained by response length using already judged verifier-correct trajectories collected during online training. Each question has an original rollout group of 16 trajectories. We stratify questions according to the number of verifier-correct trajectories in the group: $4$--$6$, $7$--$9$, $10$--$12$, and $13$--$15$. These correct-count strata serve as a policy-dependent difficulty proxy, with fewer correct responses indicating harder questions.

For each stratum, we sample eight questions under each of three random seeds. The length-only rule retains the longest correct trajectories for Qwen3-4B-Base and the shortest correct trajectories for MiMo-7B-Base, using the same positive-selection budget as the rubric rule. Spearman correlation measures the within-question association between token length and rubric score, while top-half overlap measures the fraction of trajectories shared by rubric-based and length-based selection. Questions with constant rubric scores are excluded from Spearman correlation because their rankings are undefined. Metrics are averaged across questions within each seed, then summarized by the mean and population variance across the three seed-level averages. Means are percentages; variances are in units of $10^{-3}$.

\begin{table}[!htbp]
\centering
\footnotesize
\setlength{\tabcolsep}{4pt}
\caption{Association between token length and rubric score and agreement between rubric-based and length-based selection. Each correct-count stratum contains eight sampled questions per seed, and results are aggregated over three seeds. Means are percentages; variances are in units of $10^{-3}$.}
\label{tab:score-length}
\begin{tabular}{lrrrr}
\toprule
& \multicolumn{2}{c}{Spearman}
& \multicolumn{2}{c}{Overlap}\\
\cmidrule(lr){2-3}\cmidrule(lr){4-5}
Correct count & Mean & Var. & Mean & Var.\\
\midrule
\rowcolor{TableGray}
\multicolumn{5}{c}{Qwen3-4B-Base}\\
$4$--$6$   & 9.0  & 24.1 & 44.4 & 0.4\\
$7$--$9$   & 7.0  & 2.9  & 52.8 & 5.1\\
$10$--$12$ & 9.8  & 30.5 & 49.3 & 0.1\\
$13$--$15$ & -1.5 & 36.7 & 47.4 & 1.1\\
\midrule
\rowcolor{TableGray}
\multicolumn{5}{c}{MiMo-7B-Base}\\
$4$--$6$   & 18.3 & 0.6  & 54.9 & 2.4\\
$7$--$9$   & 31.0 & 0.8  & 61.7 & 0.1\\
$10$--$12$ & 31.5 & 4.1  & 60.0 & 2.0\\
$13$--$15$ & 32.3 & 11.6 & 61.4 & 2.7\\
\bottomrule
\end{tabular}
\end{table}

Qwen exhibits only weak associations between response length and rubric score, whereas MiMo shows a modest positive association. Selection overlaps are 44.4\%--52.8\% for Qwen and 54.9\%--61.7\% for MiMo. Thus, neither Qwen's longest-first rule nor MiMo's shortest-first rule reproduces rubric-based selection. Length can accompany more complete reasoning, but it does not reliably represent process quality. These associations do not establish a causal effect of length on performance.

\subsection{PRM-Based and Rubric-Based Selection}
\label{app:prm-rubric-comparison}

Table~\ref{tab:prm-rubric-comparison} contrasts a locally deployed Qwen2.5-Math-PRM-7B scorer~\citep{zhang2025prmlessons}, as used by PROF~\citep{ye2025beyond}, with our API-based rubric judge. An existing PRM checkpoint can be reused, but it relies on dedicated process-supervision training and explicit step segmentation and separator tokens. Transfer to other domains may require adaptation or retraining. Rubric judging instead adapts criteria through instructions and evaluates complete trajectories without step markers. The PRM configuration specifies 4,096 positions,\footnote{Official model card and configuration: \url{https://huggingface.co/Qwen/Qwen2.5-Math-PRM-7B}.} whereas the API judge accommodates the long CoT trajectories used here. The PRM extracts step scores in one forward pass without autoregressive decoding and benefits from local large-batch GPU inference. API judging simplifies deployment and supports concurrency; relative speed depends on batching, hardware, and service limits. Local PRM inference consumes GPU resources without API fees, while rubric judging incurs token-based API charges.

\begin{table*}[!htbp]
\centering
\footnotesize
\setlength{\tabcolsep}{4pt}
\caption{Qualitative comparison of the specified PRM and rubric implementations. Checks and crosses indicate whether each property holds. Long-CoT support refers to the trajectories considered here.}
\label{tab:prm-rubric-comparison}
\resizebox{\textwidth}{!}{%
\begin{tabular}{lcccccc}
\toprule
Method & \shortstack{No dedicated\\scorer training} & \shortstack{Criteria changed\\via instructions} & \shortstack{No step\\markers} & \shortstack{Long-CoT\\input support} & \shortstack{No autoregressive\\decoding} & \shortstack{No input\\API fees}\\
\midrule
\shortstack[l]{PRM-based selection\\(local PRM)} & \scalebox{1.25}{$\times$} & \scalebox{1.25}{$\times$} & \scalebox{1.25}{$\times$} & \scalebox{1.25}{$\times$} & \scalebox{1.25}{$\checkmark$} & \scalebox{1.25}{$\checkmark$}\\
\shortstack[l]{Rubric-based selection\\(API judge)} & \scalebox{1.25}{$\checkmark$} & \scalebox{1.25}{$\checkmark$} & \scalebox{1.25}{$\checkmark$} & \scalebox{1.25}{$\checkmark$} & \scalebox{1.25}{$\times$} & \scalebox{1.25}{$\times$}\\
\bottomrule
\end{tabular}}
\end{table*}

\section{Judging Overhead and Estimated Input Cost}
\label{app:cost}

Table~\ref{tab:judge-time} reports the observed judge input-token usage for all mathematical and code runs. High denotes \ras{} and Low denotes Lowest-rubric. The step counts are 187 and 93 for Qwen and MiMo mathematics, and 62 and 31 for code, respectively; per-step quantities are amortized over all training steps.

Judge inputs comprise the rubric, the question, and the policy-generated trajectory, whereas the judge's output assessment is comparatively short. We therefore report estimated input costs in USD for the external judging calls, excluding output-token charges and GPU expenditure. Per-step token usage and cost divide each run total by its number of training steps.

\begin{table*}[!htbp]
\centering
\tiny
\setlength{\tabcolsep}{3.6pt}
\renewcommand{\arraystretch}{1.08}
\caption{Judge input-token usage and estimated input cost in USD for mathematical and code training. Per-step values divide each run total by its number of training steps.}
\label{tab:judge-time}
\resizebox{\textwidth}{!}{
\begin{tabular}{lllcrrrrr}
\toprule
\multirow{2}{*}{Domain} & \multirow{2}{*}{Model} & \multirow{2}{*}{Regime}
& \multirow{2}{*}{Selection} & \multirow{2}{*}{Steps}
& \multicolumn{2}{c}{Input tokens} & \multicolumn{2}{c}{Estimated input cost (USD)}\\
\cmidrule(lr){6-7}\cmidrule(lr){8-9}
& & & & & Total & Per step & Total & Per step\\
\midrule
\multirow{8}{*}{Math}
& \multirow{4}{*}{Qwen3-4B}
& \multirow{2}{*}{$8\!\rightarrow\!4$}  & High & 187 & $1.8\!\times\!10^{7}$ & $9.7\!\times\!10^{4}$ & 2.70 & 0.014\\
& &                                      & Low  & 187 & $1.2\!\times\!10^{7}$ & $6.3\!\times\!10^{4}$ & 1.77 & 0.009\\
& & \multirow{2}{*}{$16\!\rightarrow\!8$} & High & 187 & $4.4\!\times\!10^{7}$ & $2.4\!\times\!10^{5}$ & 6.61 & 0.035\\
& &                                      & Low  & 187 & $2.5\!\times\!10^{7}$ & $1.4\!\times\!10^{5}$ & 3.80 & 0.020\\
\cmidrule(lr){2-9}
& \multirow{4}{*}{MiMo-7B}
& \multirow{2}{*}{$8\!\rightarrow\!4$}  & High & 93 & $3.0\!\times\!10^{7}$ & $3.2\!\times\!10^{5}$ & 4.41 & 0.047\\
& &                                      & Low  & 93 & $3.0\!\times\!10^{7}$ & $3.3\!\times\!10^{5}$ & 4.54 & 0.049\\
& & \multirow{2}{*}{$16\!\rightarrow\!8$} & High & 93 & $7.5\!\times\!10^{7}$ & $8.0\!\times\!10^{5}$ & 10.14 & 0.109\\
& &                                      & Low  & 93 & $7.9\!\times\!10^{7}$ & $8.5\!\times\!10^{5}$ & 10.86 & 0.117\\
\midrule
\multirow{8}{*}{Code}
& \multirow{4}{*}{Qwen3-4B}
& \multirow{2}{*}{$8\!\rightarrow\!4$}  & High & 62 & $3.0\!\times\!10^{6}$ & $4.9\!\times\!10^{4}$ & 0.45 & 0.007\\
& &                                      & Low  & 62 & $2.9\!\times\!10^{6}$ & $4.7\!\times\!10^{4}$ & 0.43 & 0.007\\
& & \multirow{2}{*}{$16\!\rightarrow\!8$} & High & 62 & $7.2\!\times\!10^{6}$ & $1.2\!\times\!10^{5}$ & 1.08 & 0.017\\
& &                                      & Low  & 62 & $7.3\!\times\!10^{6}$ & $1.2\!\times\!10^{5}$ & 1.10 & 0.018\\
\cmidrule(lr){2-9}
& \multirow{4}{*}{MiMo-7B}
& \multirow{2}{*}{$8\!\rightarrow\!4$}  & High & 31 & $8.1\!\times\!10^{6}$ & $2.6\!\times\!10^{5}$ & 1.21 & 0.039\\
& &                                      & Low  & 31 & $8.5\!\times\!10^{6}$ & $2.7\!\times\!10^{5}$ & 1.27 & 0.041\\
& & \multirow{2}{*}{$16\!\rightarrow\!8$} & High & 31 & $2.0\!\times\!10^{7}$ & $6.3\!\times\!10^{5}$ & 2.92 & 0.094\\
& &                                      & Low  & 31 & $2.1\!\times\!10^{7}$ & $6.7\!\times\!10^{5}$ & 3.08 & 0.099\\
\bottomrule
\end{tabular}}
\end{table*}

Across reported runs, input expenditure ranges from USD
0.43 to 10.86 per run, totaling approximately USD 56.37
across 16 runs. API expenditure depends on training volume, the number of trajectories judged, and their lengths. Larger rollout budgets increase judging expenditure in every setting. MiMo's longer CoT trajectories require more input tokens and incur higher costs than Qwen's in corresponding settings. Although High and Low share the judging procedure, their costs differ as on-policy response lengths evolve. These estimates quantify the API overhead associated with trajectory selection.

\section{Qualitative Case Studies}
\label{app:cases}

We present eight verifier-correct trajectories, covering higher- and lower-quality mathematical and code responses from both models. Each figure shows the problem, response excerpts, and the judge's dimension scores and assessment rationale recorded during training. These cases illustrate process-quality differences among verifier-correct outputs receiving the same positive reward.

\subsection{Mathematical Reasoning}
\label{app:math-cases}

\begin{figure*}[!ht]
\centering
\includegraphics[width=0.94\textwidth,height=0.68\textheight,keepaspectratio]{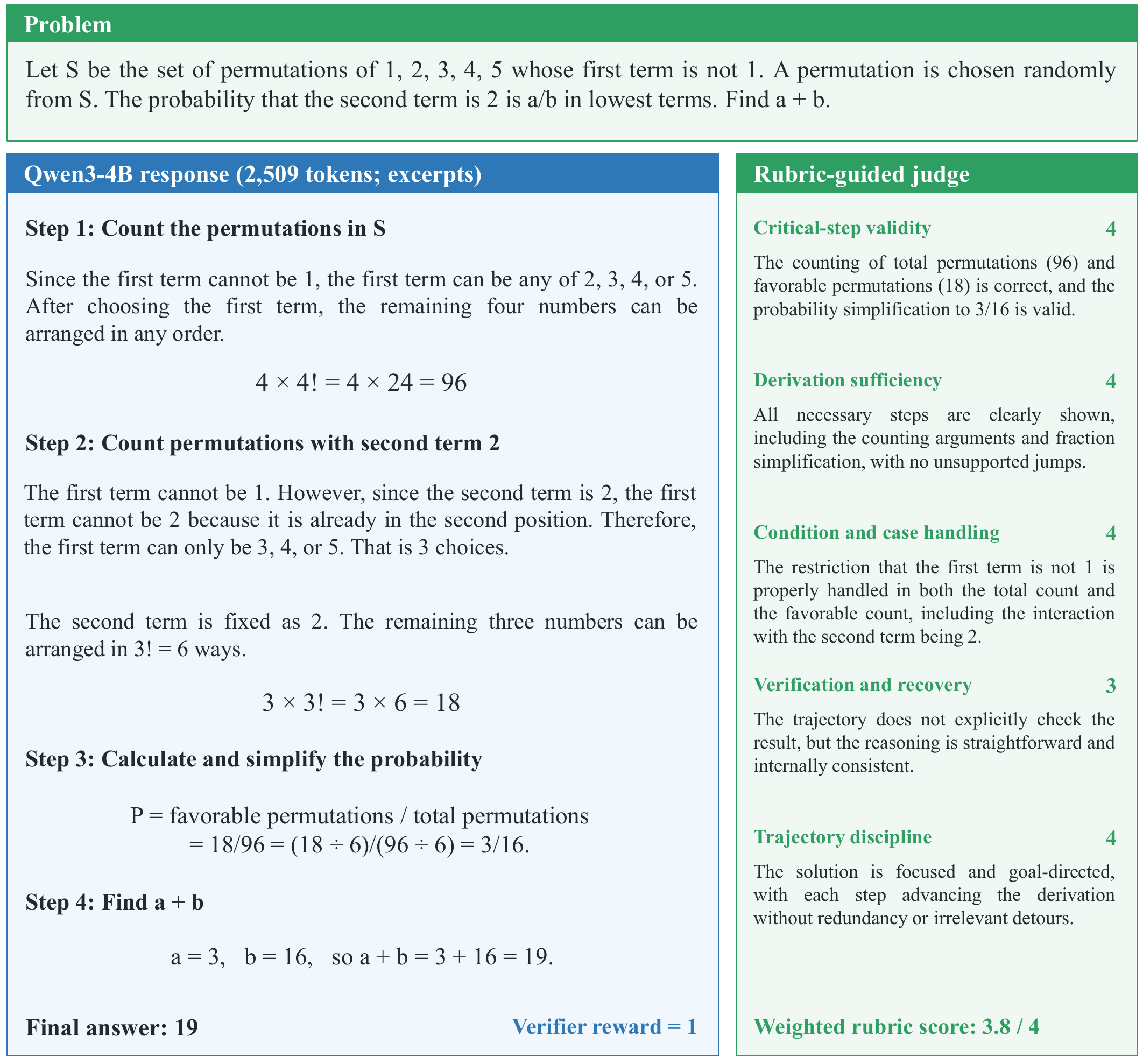}
\caption{Qwen3-4B-Base mathematical case with supported counting; rubric score 3.8. The derivation handles the positional restriction explicitly, although no independent verification is provided.}
\label{fig:qwen-math-good}
\end{figure*}

\paragraph{Qwen: valid counting under a restriction.} Figure~\ref{fig:qwen-math-good} correctly counts 96 admissible permutations and 18 favorable cases, explicitly accounting for the interaction between the first-position restriction and the fixed second element. The probability $3/16$ yields the correct answer 19. Its rubric score of 3.8 reflects valid, sufficient, focused reasoning, with verification and recovery scored 3 because no independent check is shown. This case shows that concise reasoning can satisfy the core rubric criteria without exhaustive self-checking.

\begin{figure*}[!ht]
\centering
\includegraphics[width=0.94\textwidth,height=0.68\textheight,keepaspectratio]{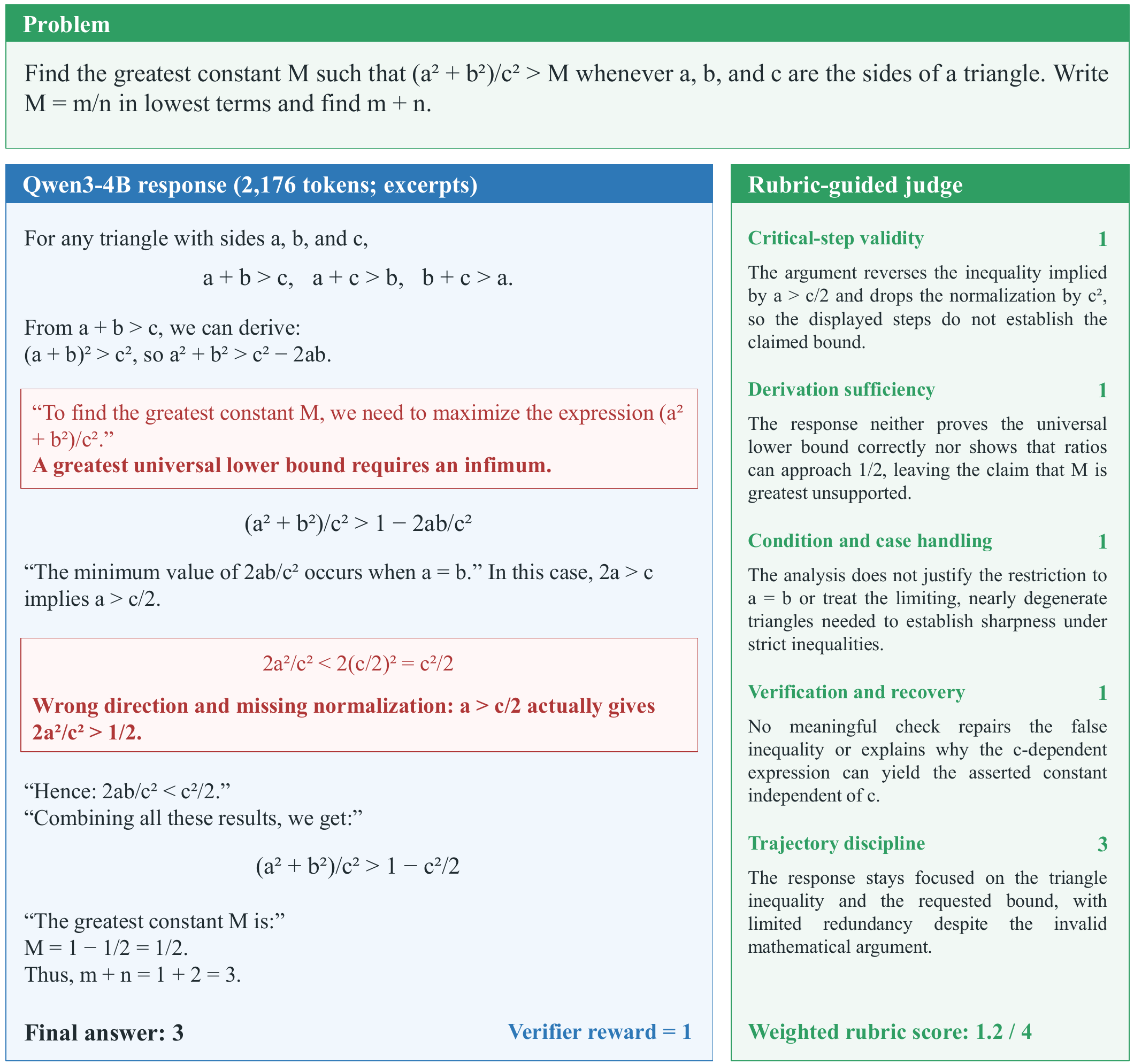}
\caption{Qwen3-4B-Base mathematical case with invalid inequalities; rubric score 1.2. The correct final constant conceals reversed inequalities and missing normalization in the derivation.}
\label{fig:qwen-math-bad}
\end{figure*}

\clearpage
\paragraph{Qwen: correct bound from an invalid derivation.} Figure~\ref{fig:qwen-math-bad} reaches the correct constant $M=1/2$ but confuses maximization with finding a universal lower bound, reverses an inequality, and drops normalization by $c^2$. It also fails to establish sharpness near degenerate triangles. The judge assigns a rubric score of 1.2, illustrating how a verifier-correct answer can conceal unsupported intermediate steps. Retaining such a trajectory would expose the update to invalid reasoning that the positive outcome reward cannot distinguish.

\begin{figure*}[!ht]
\centering
\includegraphics[width=0.94\textwidth,height=0.68\textheight,keepaspectratio]{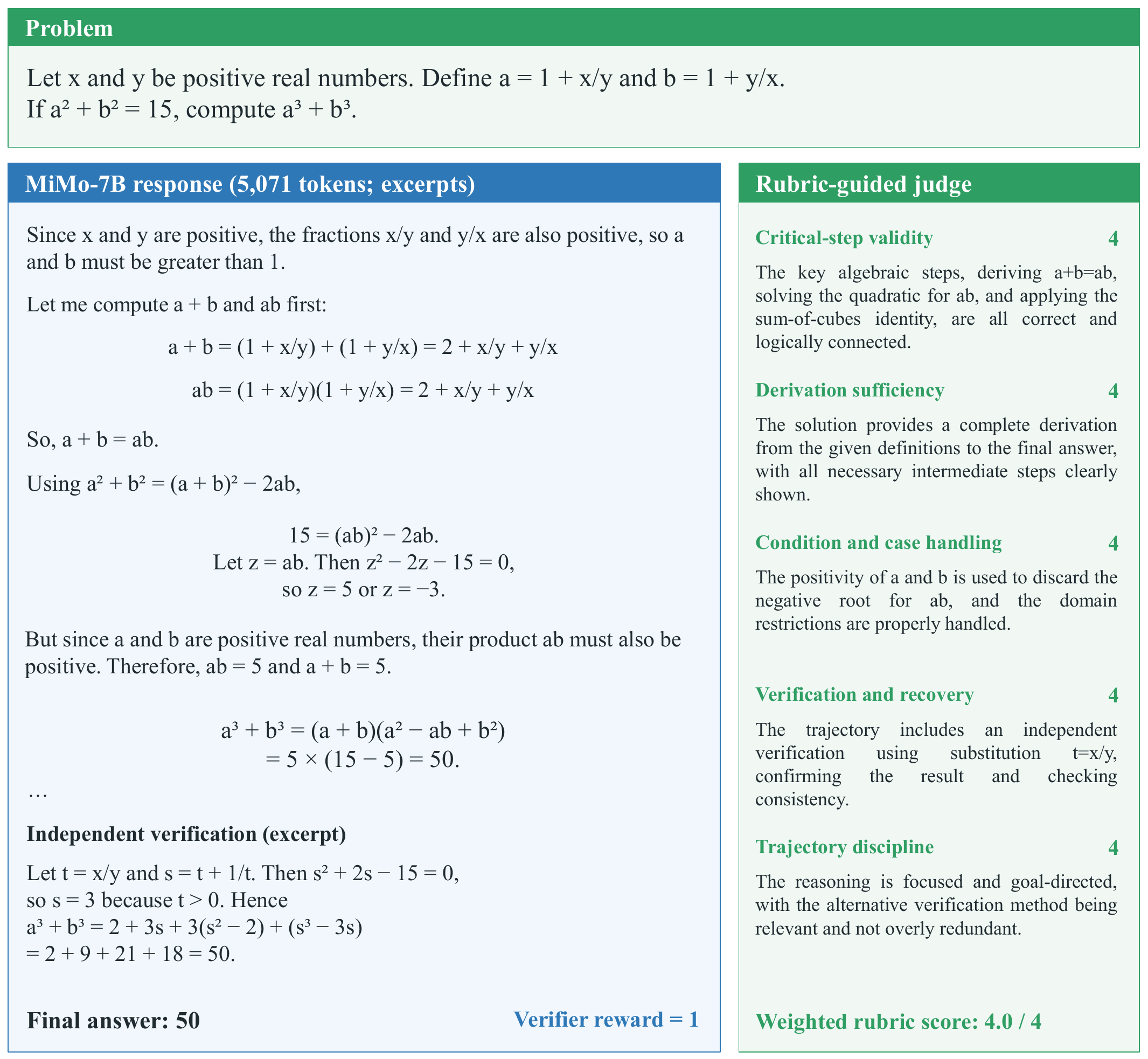}
\caption{MiMo-7B-Base mathematical case with a complete derivation and independent verification; rubric score 4.0. Positivity resolves the candidate ambiguity, and an alternative substitution confirms the result.}
\label{fig:mimo-math-good}
\end{figure*}

\clearpage
\paragraph{MiMo: complete algebra with independent verification.} Figure~\ref{fig:mimo-math-good} derives $a+b=ab$, uses positivity to select $ab=5$, and obtains $a^3+b^3=50$. An alternative substitution independently verifies the result. The rubric score of 4.0 rewards a complete derivation, explicit condition handling, and meaningful verification, rather than the correct final answer alone.

\begin{figure*}[!ht]
\centering
\includegraphics[width=0.94\textwidth,height=0.68\textheight,keepaspectratio]{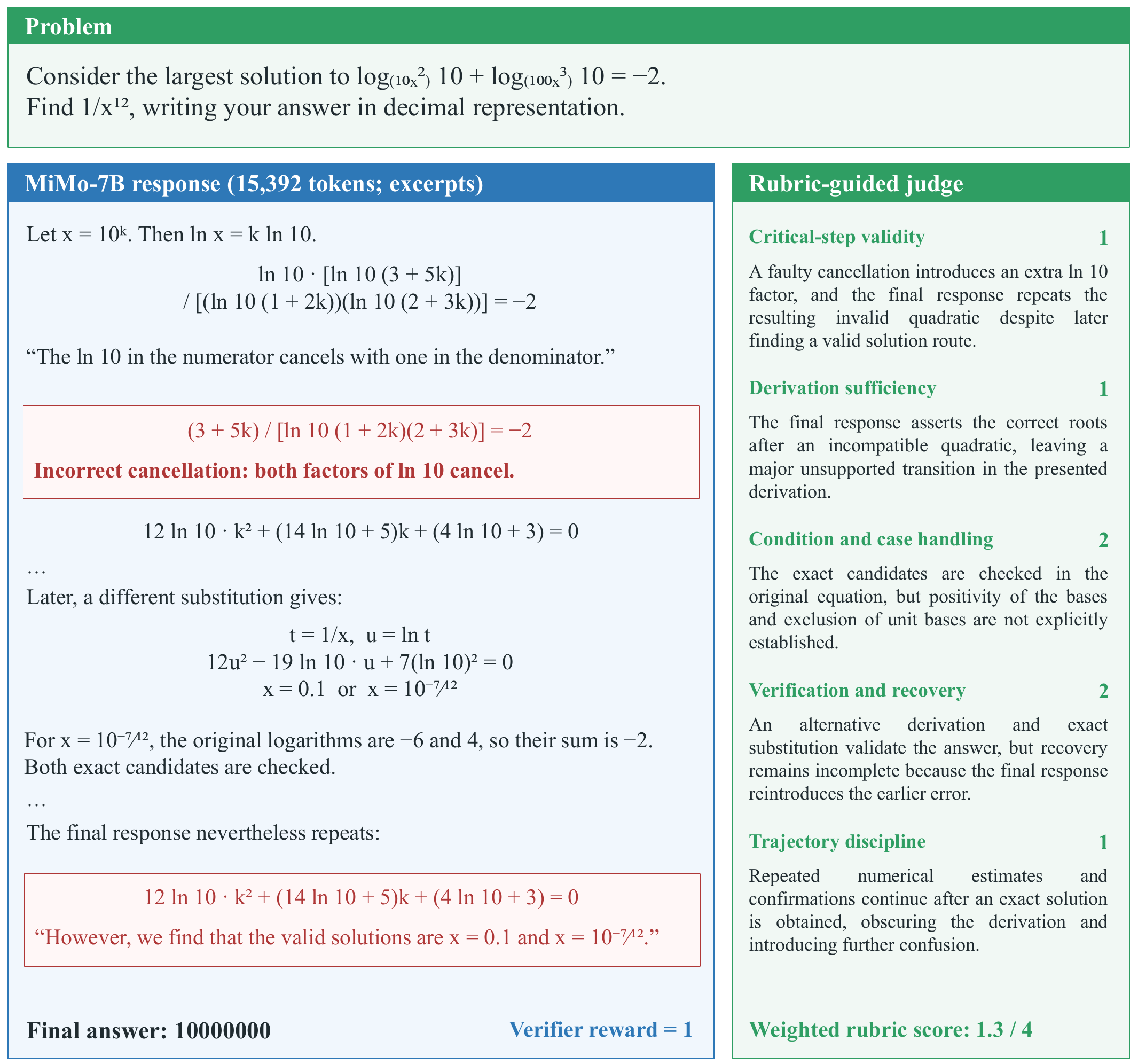}
\caption{MiMo-7B-Base mathematical case with unresolved cancellation errors; rubric score 1.3. Later checks recover the correct candidates but leave the final explanation internally inconsistent.}
\label{fig:mimo-math-bad}
\end{figure*}

\clearpage
\paragraph{MiMo: incomplete recovery from an algebraic error.} Figure~\ref{fig:mimo-math-bad} introduces an erroneous logarithmic factor through faulty cancellation. Although a later route finds and checks the correct candidates, the final explanation repeats the invalid quadratic and jumps to the correct roots. The judge assigns a rubric score of 1.3, reflecting unresolved inconsistency, incomplete recovery, and repetitive checking despite the verifier-correct answer. The recovery dimension therefore considers whether an error is resolved in the reasoning ultimately presented, not merely whether a correct answer appears later.

\clearpage
\subsection{Code Reasoning}
\label{app:code-cases}

\begin{figure*}[!ht]
\centering
\includegraphics[width=0.94\textwidth,height=0.68\textheight,keepaspectratio]{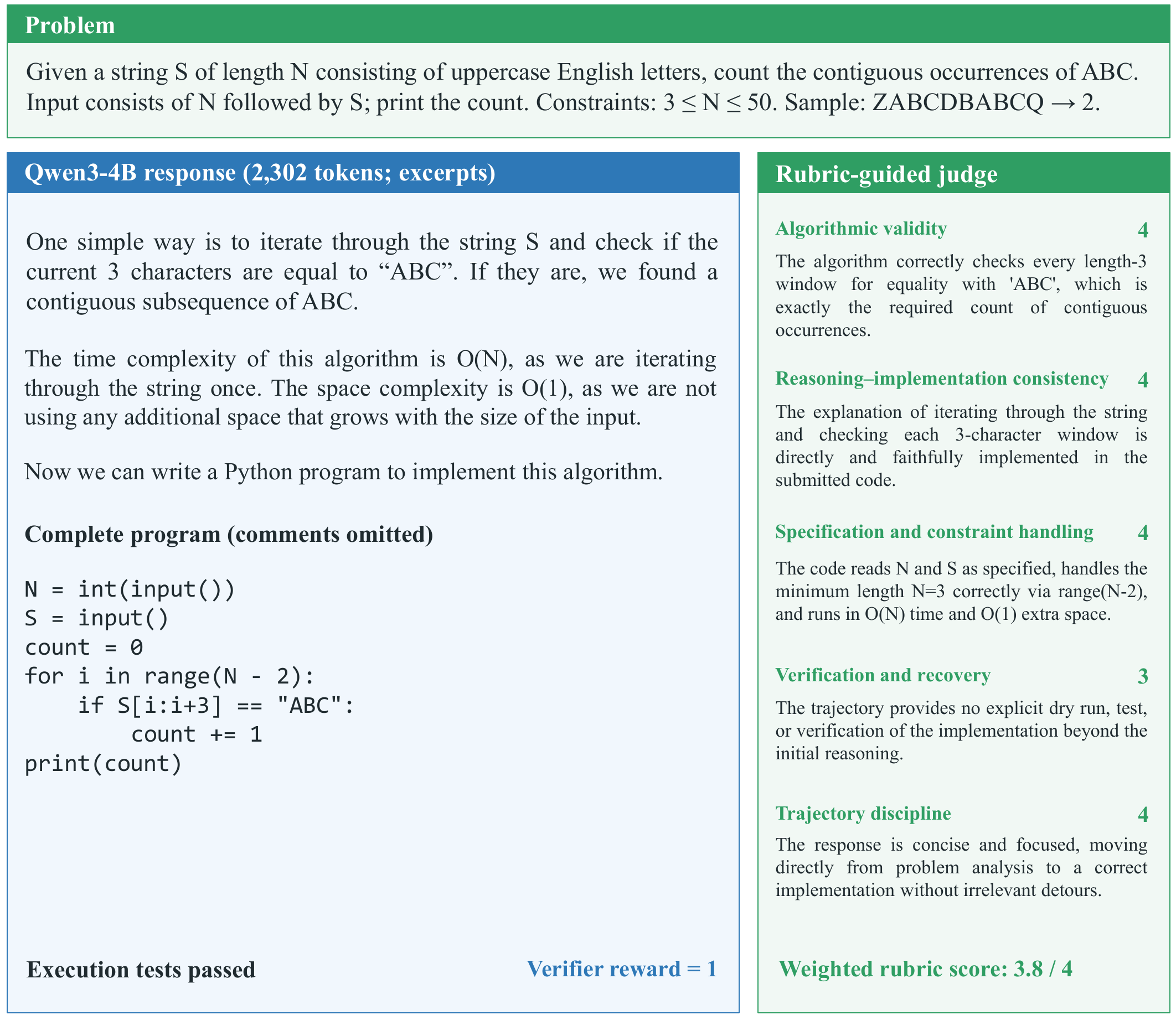}
\caption{Qwen3-4B-Base code case with consistent window scanning; rubric score 3.8. The implementation faithfully realizes the stated algorithm, while explicit testing is absent.}
\label{fig:qwen-code-good}
\end{figure*}

\paragraph{Qwen: faithful implementation of a simple scan.} Figure~\ref{fig:qwen-code-good} counts contiguous occurrences of \texttt{ABC} by checking every length-three window. The implementation follows the stated linear-time algorithm and handles the minimum input length. Its rubric score of 3.8 reflects sound reasoning and implementation, while verification and recovery receives 3 because the response provides no explicit dry run or independent test. This illustrates why rubric selection need not favor longer explanations when a short argument already clearly justifies the algorithm and supports the implementation.

\begin{figure*}[!ht]
\centering
\includegraphics[width=0.94\textwidth,height=0.68\textheight,keepaspectratio]{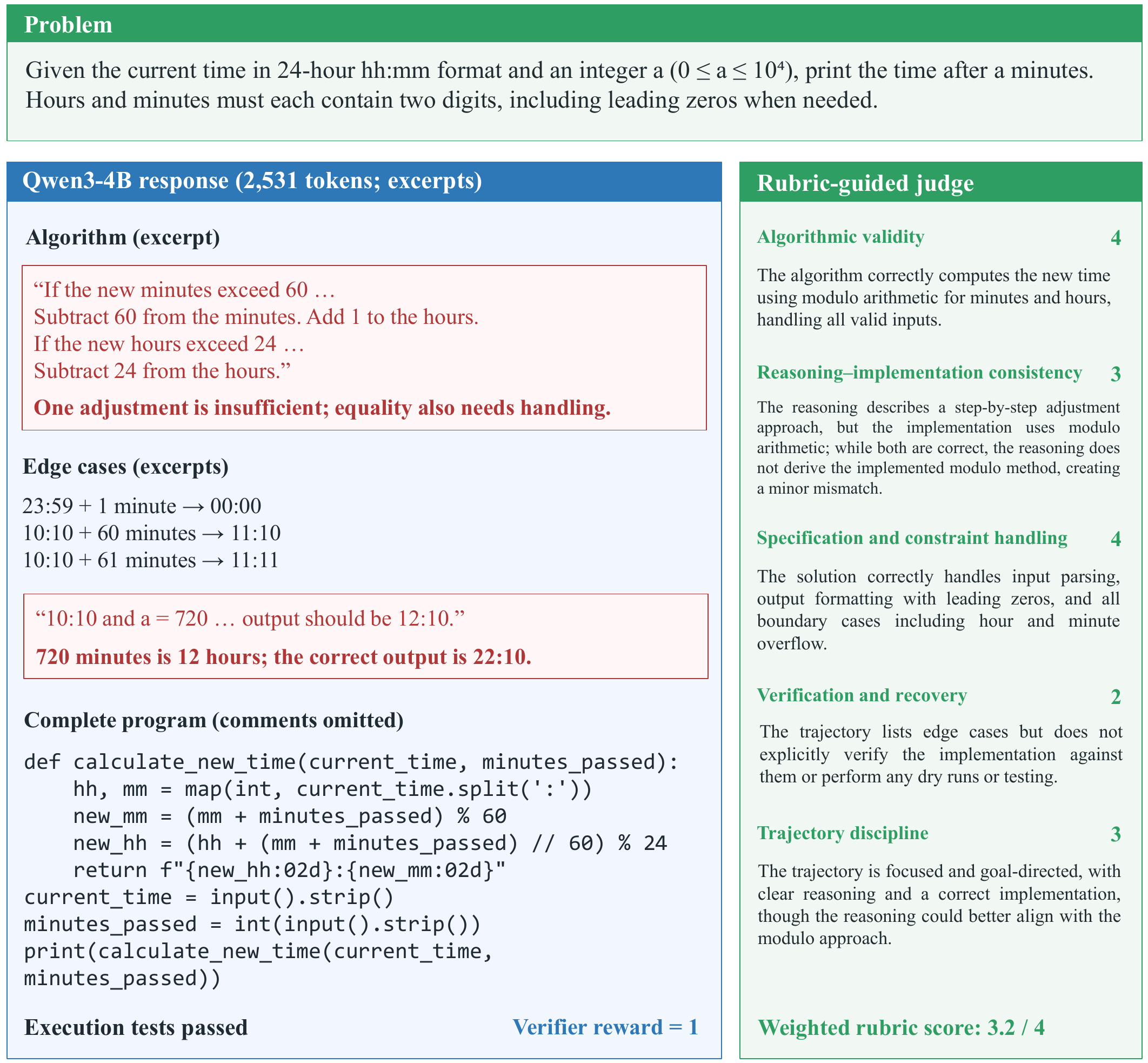}
\caption{Qwen3-4B-Base code case with correct implementation but flawed explanation and checking; rubric score 3.2. Modulo arithmetic yields correct execution despite an erroneous manual example and incomplete overflow reasoning.}
\label{fig:qwen-code-bad}
\end{figure*}

\clearpage
\paragraph{Qwen: correct code with unreliable explanatory checks.} Figure~\ref{fig:qwen-code-bad} implements time addition correctly using modulo arithmetic, but the prose describes insufficient one-step overflow adjustments and gives an incorrect result for adding 720 minutes. The score of 3.2 distinguishes executable correctness from reasoning--implementation consistency and effective verification. The annotations also expose shortcomings in the judge rationale, which understates the error in the informal algorithm. The case motivates auditing judge rationales as well as aggregate scores when assessing selection reliability.

\begin{figure*}[!ht]
\centering
\includegraphics[width=0.94\textwidth,height=0.68\textheight,keepaspectratio]{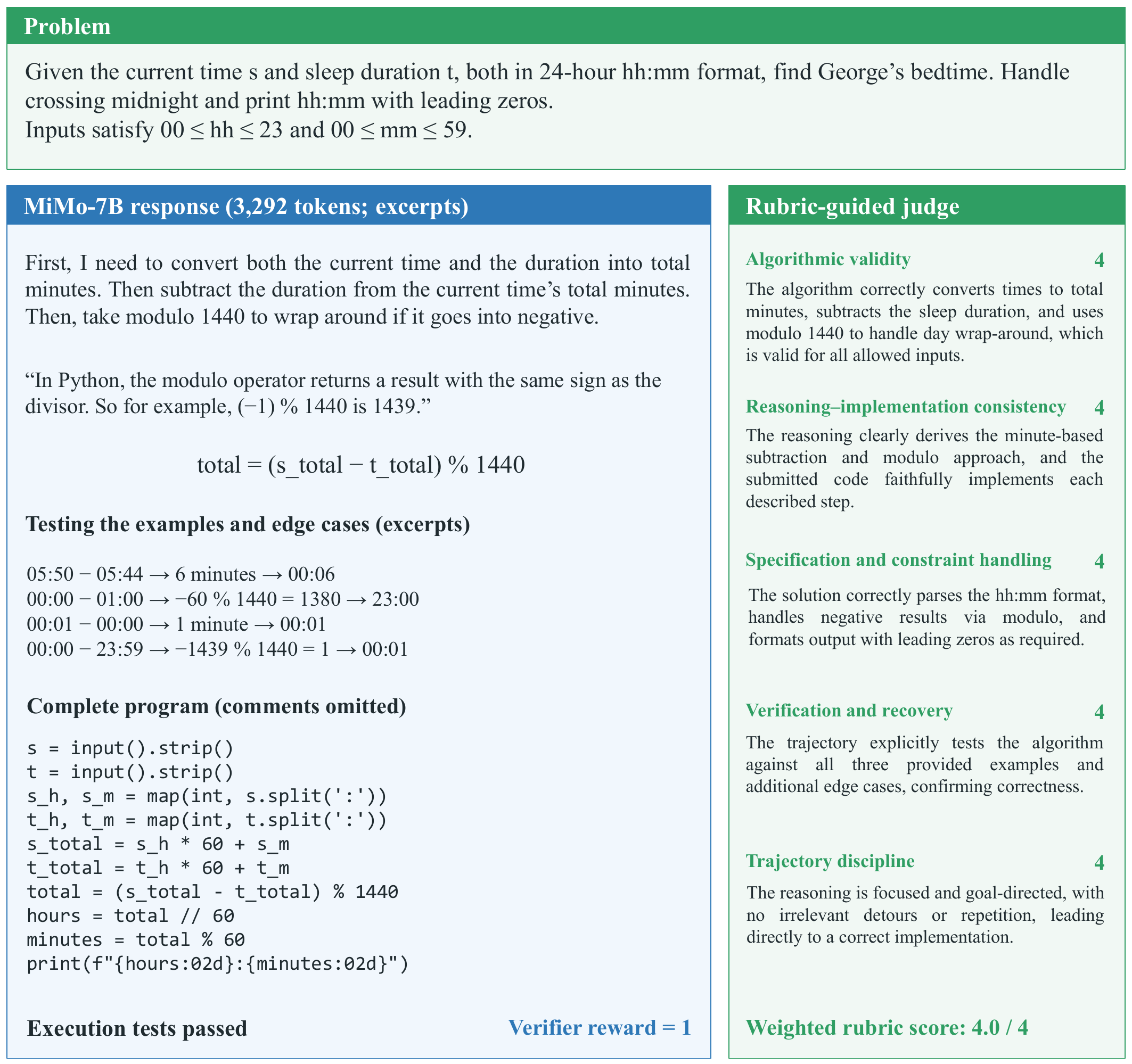}
\caption{MiMo-7B-Base code case with consistent time arithmetic and boundary checks; rubric score 4.0. Midnight crossing and output formatting are verified through examples consistent with the program.}
\label{fig:mimo-code-good}
\end{figure*}

\clearpage
\paragraph{MiMo: consistent reasoning and boundary verification.} Figure~\ref{fig:mimo-code-good} converts clock times to minutes, subtracts the sleep duration, and applies modulo 1440 to handle midnight crossing. The explanation matches the program and checks examples including negative differences and leading-zero output. The rubric score of 4.0 reflects both correct execution and explicit, useful verification. These targeted checks illustrate how verification can support confidence in boundary handling without requiring an extended trajectory.

\begin{figure*}[!ht]
\centering
\includegraphics[width=0.94\textwidth,height=0.68\textheight,keepaspectratio]{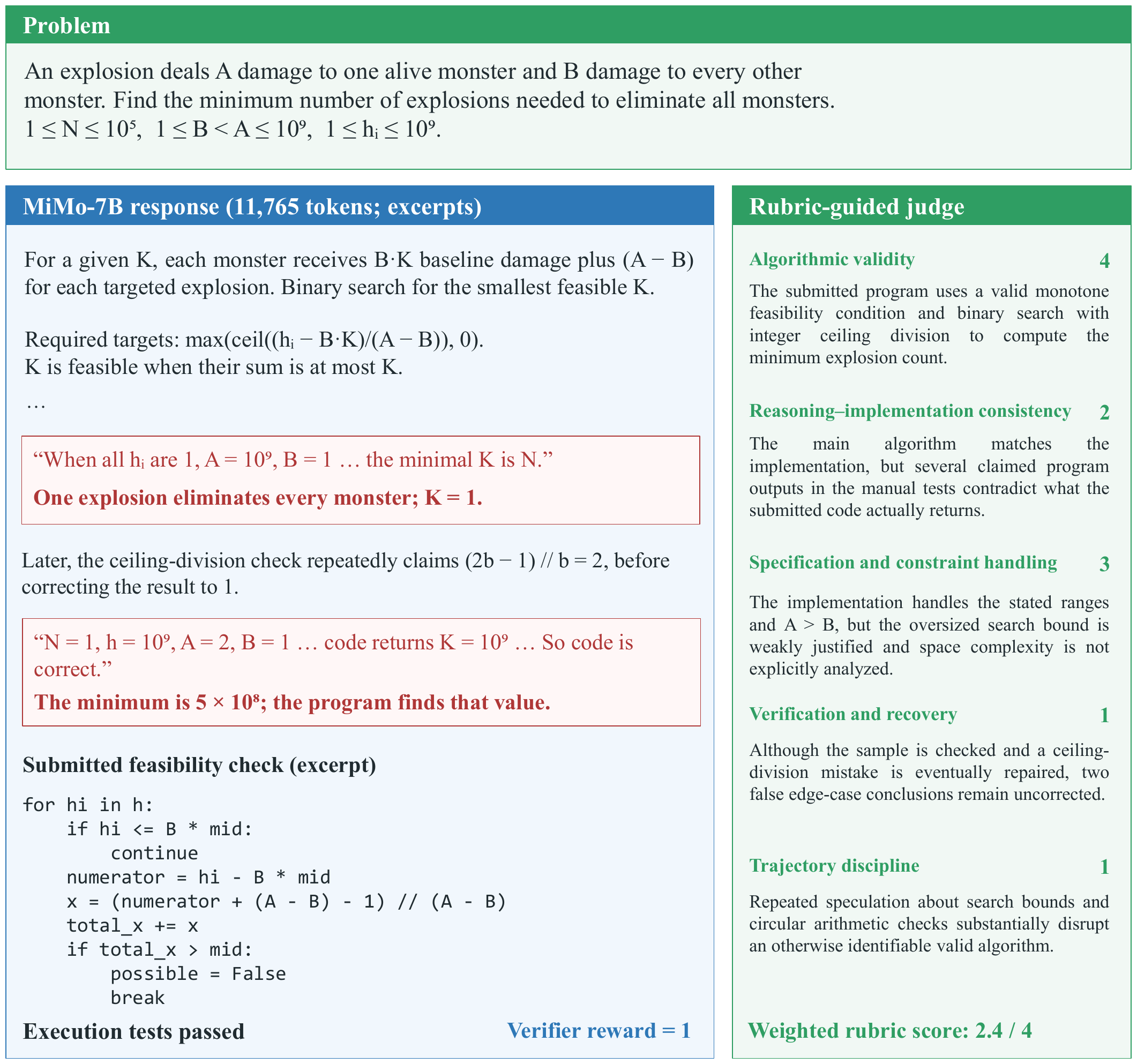}
\caption{MiMo-7B-Base code case with valid binary search but incorrect manual checks; rubric score 2.4. Repeated ceiling-division errors weaken verification and reasoning consistency despite a sound search algorithm and correct execution on supplied tests.}
\label{fig:mimo-code-bad}
\end{figure*}

\clearpage
\paragraph{MiMo: valid search undermined by false manual tests.} Figure~\ref{fig:mimo-code-bad} uses a valid monotone feasibility test and binary search, but several manual checks contradict the program, including claims about the all-unit-health case and a single large-health monster. Repeated ceiling-division mistakes and speculation obscure the argument and leave the checking process internally inconsistent. The judge assigns a rubric score of 2.4, preserving the high algorithmic-validity score while penalizing consistency, verification and recovery, and trajectory discipline. Dimension-level assessment separates algorithmic soundness from unreliable verification, which execution-based rewards alone do not reveal.

\end{document}